\documentclass[11pt,letterpaper]{article}
\usepackage[margin=1in]{geometry}

\usepackage{times}

\usepackage[utf8]{inputenc}
\usepackage[T1]{fontenc}
\usepackage{url}
\usepackage{booktabs}
\usepackage{amsfonts}
\usepackage{microtype}
\usepackage{subcaption}

\usepackage{natbib}
\usepackage{amsfonts,bm}
\usepackage{amsmath, amssymb, amsthm, mathtools}
\usepackage{xspace}
\usepackage{enumitem}
\usepackage{caption}
\usepackage{graphicx}
\usepackage{xcolor}
\usepackage{multirow}
\usepackage[hidelinks]{hyperref}

\usepackage[capitalize,noabbrev]{cleveref}

\usepackage{aliascnt}
\newcommand{\newsibtheorem}[3]{%
  \newaliascnt{#1}{theorem}%
  \newtheorem{#1}[#1]{#2}%
  \aliascntresetthe{#1}%
  \crefname{#1}{#2}{#3}%
  \Crefname{#1}{#2}{#3}%
}
\theoremstyle{plain}
\newtheorem{theorem}{Theorem}
\newsibtheorem{proposition}{Proposition}{Propositions}
\newsibtheorem{lemma}{Lemma}{Lemmas}
\newsibtheorem{corollary}{Corollary}{Corollaries}
\theoremstyle{definition}
\newsibtheorem{definition}{Definition}{Definitions}
\newsibtheorem{assumption}{Assumption}{Assumptions}
\newsibtheorem{problem}{Problem}{Problems}
\theoremstyle{remark}
\newsibtheorem{remark}{Remark}{Remarks}

\newcommand{\R}{\mathbb{R}}
\newcommand{\eps}{\varepsilon}

\newcommand{\algo}{\textsc{NC-Sinkhorn}\xspace}
 \usepackage{algpseudocode}
\usepackage{algorithm}

\allowdisplaybreaks

\title{Non-Conservative Sinkhorn: \\ Optimal Transport with Dissipation}

\author{%
    \normalfont\normalsize
    Atithi Acharya$^{1}$\thanks{\texttt{atithi.acharya@jpmchase.com}, \texttt{yue.sun@jpmchase.com}} \quad
    Yue Sun$^{1}$\footnotemark[1] \quad
    Rudy Raymond$^{1}$ \quad
    Javier Lopez-Piqueres$^{1}$ \\
    Brandon Augustino$^{1}$ \quad
    Shouvanik Chakrabarti$^{1}$ \quad
    Junhyung Lyle Kim$^{1}$ \quad
    Charlie Che$^{2}$ \\
    \vspace{4pt}\\
    {\small $^{1}$Global Technology Applied Research, JPMorganChase, New York, NY 10001, USA} \\
    {\small $^{2}$Quantitative Trading \& Research, JPMorganChase, New York, NY 10179, USA}
}
\date{August 2026}

\begin{document}

\maketitle

\begin{abstract}

Optimal transport (OT) assumes mass is conserved, yet in many settings, including portfolio rebalancing with transaction costs, Mixture-of-Experts routing, and logistics with spoilage, mass \emph{dissipates} in transit.
We develop \algo, the first scalable Sinkhorn-type solver for discrete \emph{non-conservative} OT (NC-OT), where an edge-dependent preservation map $m_{ij}\!\le\!1$ encodes edge-dependent mass loss while hard marginal constraints are maintained.
Edge-dependent mass loss breaks the rank-one factorization that makes classical Sinkhorn efficient;
we identify a \emph{dual consistency} condition unique to NC-OT and enforce it via a coupled Newton step that preserves $O(NM)$ per-iteration cost.  
We establish convergence for exact column projections and a safeguarded finite-Newton variant, and give a separate $O(\delta^{-2})$ feasibility bound for a sequential variant. Structured preservation maps admit progressively cheaper updates, including an $O(N{+}M)$ closed form in the separable cost-aligned case $c=1-m$.
On benchmarks up to $N{=}5{,}000$, \algo achieves over $600\times$ speedup versus LP solvers.
We demonstrate two applications: portfolio rebalancing with transaction costs and taxes, where the separable bid--ask structure yields real-time solves for large portfolios; and Mixture-of-Experts routing, where the converged NC-OT transport plan is \emph{exactly} quality-weighted balanced, without auxiliary losses or token dropping, while matching or exceeding standard baselines.

\end{abstract}

 \section{Introduction}\label{sec:intro}

Optimal transport (OT) is a principled framework for comparing and transforming probability distributions at minimal cost that dates back centuries~\citep{monge1781memoire, kantorovich1942translation}. Though one can model and solve OT using standard methods for linear programming (LP), the previous decade saw incredible progress, both in theory and in practice, using methods based on entropic regularization and matrix scaling~\citep{cuturi2013sinkhorn,altschuler2017near,dvurechensky2018computational}. Through these developments, OT has become a foundational tool across machine learning, with applications ranging from domain adaptation~\citep{courty2017optimal} and generative modeling~\citep{arjovsky2017wasserstein,genevay2018learning} to computational biology~\citep{schiebinger2019optimal} and NLP~\citep{kusner2015word}. 

\begin{figure}[t]
    \centering
    \includegraphics[width=0.7\linewidth]{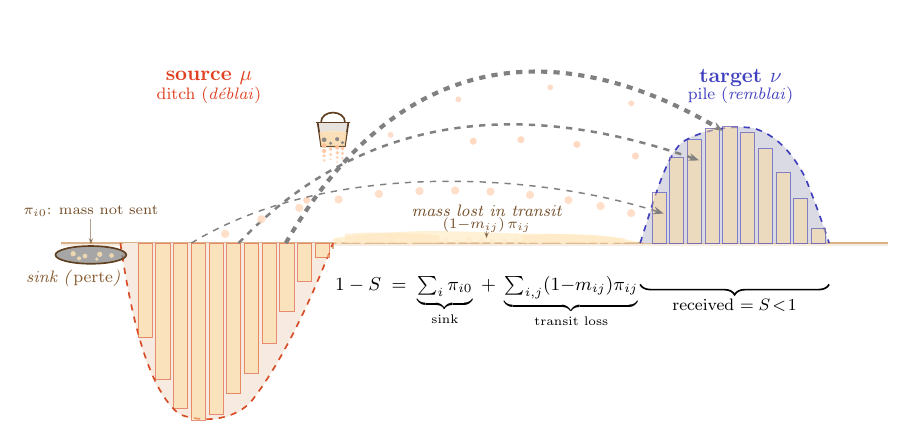}
    \caption{Non-conservative OT (NC-OT), illustrated via Leaky Monge's earth-moving metaphor.
    Mass is carried from the \emph{source} (ditch) to the \emph{target} (pile) through leaky buckets: each edge $(i,j)$ preserves only a fraction $m_{ij}$ of its load.
    Two dissipation mechanisms reduce the total mass received ($S<1$): the \emph{sink} ($\pi_{i0}$, mass the optimizer chose not to send) and \emph{transit loss} ($(1{-}m_{ij})\pi_{ij}$, mass lost en route).
    Thicker arcs carry more mass; the trail of fallen grains grows with the loss factor $1{-}m_{ij}$.}
    \label{fig:ncot-monge}
    \vspace{-10pt}
\end{figure}

A defining feature of standard OT is \emph{mass conservation}: all mass leaving the source(s) arrives at the destination(s)~\citep{villani2009optimal,peyre2019computational}. This assumption is violated in many real-world settings where one would like to apply the OT framework. In logistics, goods spoil during transit; for communication networks, channel noise and packet drops dissipate a source--destination-dependent fraction of transmitted information; in portfolio rebalancing, transaction costs dissipate value; and in MoE routing, mismatched expert--token pairs degrade representation quality.
In each case, network edges $(i,j)$ have an associated \emph{preservation factor} $m_{ij} \le 1$ specifying the fraction of mass (or quality) that survives transport (\cref{fig:ncot-monge}).
The total mass received is strictly less than the total mass sent, yet the target distribution must be matched exactly in \emph{shape}. 

Existing frameworks for mass-varying transport, including unbalanced OT~\citep{liero2018optimal,chizat2018unbalanced,TreZua23} and partial transport~\citep{caffarelli2010free,chapel2020partial,bonneel2019spot}, handle mass variation through soft marginal penalties or exogenous budgets but do not model \emph{which edges} cause loss (\cref{sec:related}).
We study \emph{non-conservative OT} (NC-OT)~\citep{kovacova2025non}, where the marginal constraints remain \emph{hard} but each edge $(i,j)$ dissipates a specified fraction $1-m_{ij}$ of the mass it carries; standard OT is recovered when $m_{ij} = 1$ for all $(i,j)$.
\citet{kovacova2025non} established existence, optimality, and strong duality for NC-OT in the continuous setting, but did not develop computational algorithms.
We lift the entropic regularization paradigm~\citep{cuturi2013sinkhorn} to NC-OT, developing \algo (Algorithm~\ref{algo:nc-sinkhorn}), the first scalable solver with $O(NM)$ per-iteration cost.

\paragraph{Challenges.} LP solvers apply directly to NC-OT, but scale empirically as $\Theta(N^{2.6})$ to $\Theta(N^{3.2})$ (\cref{tab:scaling-full}), becoming prohibitive beyond a few thousand variables. 
Extending Sinkhorn-type methods is also non-trivial:
the edge-dependent exponent $m_{ij}$ breaks the rank-one plan factorization,
and a \emph{dual consistency constraint} $\sum_j \nu_j \log v_j = 0$, a binding requirement with no analogue in balanced OT, must be actively enforced; ignoring it causes convergence to a \emph{wrong} fixed point (\cref{fig:convergence}).
Alternative frameworks such as generalized network flows also do not apply, since the global coupling through~$S$ breaks flow-conservation locality (\cref{sec:related}).

We address these challenges by developing \algo, the first scalable solver for entropically regularized NC-OT, and prove its convergence.
Our contributions are:\looseness-1
\vspace{-1mm}
\begin{itemize}[leftmargin=.3cm,itemsep=.05cm,topsep=0cm,parsep=2pt]
    \item A \emph{dual consistency constraint} $\sum_j \nu_j \log v_j = 0$ with no analogue in balanced OT (\cref{lem:gauge}).  We show that without it the Sinkhorn iteration converges to a suboptimal fixed point (\cref{fig:convergence}), and enforce it via a coupled column Newton step using the Sherman--Morrison formula at $O(NM)$ per iteration (\cref{sec:method}). The independent column iteration, a natural first attempt, serves as a baseline throughout.

    \item \emph{Convergence guarantees}: exact column solves give convergence to the unique optimum by alternating I-projections under KL divergence (\cref{thm:convergence-main}). For an exact-arithmetic, Armijo-safeguarded finite-Newton variant taking at least one step in every nonstationary column block, we prove global convergence with a problem-dependent linear dual-gap rate (\cref{thm:deployed-main}); unsafeguarded full Newton steps are checked numerically (\cref{rmk:ascent-check}).

    \item A \emph{structural hierarchy} of three regimes based on the factored form of $m$: when $m \equiv 1$ (balanced OT), the classical Sinkhorn update is recovered; when $m_{ij} = m_j$ (destination-only losses), the column update admits a closed-form power law; and for separable or general $m$ a Newton step is required (\cref{tab:hierarchy-small}). 
    \item Two applications demonstrating breadth: \emph{portfolio rebalancing} with transaction costs, where $m_{ij} = (P_i^b/q_i)(q_j/P_j^a)$ captures bid-ask spread losses and \algo finishes the measured $N{=}5{,}000$ instance in seconds at fixed $\eps=0.01$ while both LP solvers exceed a 3-hour cap (\cref{fig:convergence-rate}a, \cref{sec:portfolio}); and \emph{Mixture-of-Experts} (MoE) token routing, where the converged NC-OT transport plan is quality-weighted balanced \emph{by construction} (we separately measure executed Top-2 routing, which this guarantee does not cover), without auxiliary losses, capacity caps, or token dropping, outperforming Switch Transformer capacity constraints~\citep{fedus2022switch}, expert-choice routing~\citep{zhou2022mixture}, and balanced Sinkhorn baselines~\citep{lewis2021base} (\cref{sec:moe}).
\end{itemize}

\subsection{Related Work}\label{sec:related}

Unbalanced OT (U-OT)~\citep{liero2018optimal,chizat2018unbalanced,TreZua23} handles mass variation by \emph{softening} marginal constraints via divergence penalties. 
Mass can appear or vanish anywhere, controlled by global penalty weights, but U-OT does not model \emph{which edges} cause the loss: two plans with identical marginal violations can produce very different preserved masses~$S$. 
U-OT thus has soft marginals and global, edge-agnostic mass variation, whereas NC-OT has hard marginals and edge-specific mass dissipation.
One cannot recover NC-OT solutions by tuning U-OT penalty weights (\cref{sec:app-uot-comparison}).
Partial transport~\citep{caffarelli2010free,chapel2020partial,bonneel2019spot} also differs on three axes:
the total transported mass is an exogenous parameter (not endogenous as in NC-OT), mass is moved losslessly or not at all, and pointwise bounds replace NC-OT's proportional shape constraint $\sum_i m_{ij}\pi_{ij}=\nu_j S$.

The classical Sinkhorn algorithm~\citep{sinkhorn1964relationship,cuturi2013sinkhorn} exploits the rank-one plan factorization $\pi_{ij}\propto u_i K_{ij} v_j$, reducing optimal transport to alternating diagonal rescaling.
Extensions to martingale OT~\citep{demarch2019entropic,ecksteinkupper2021computation} break this factorization but retain \emph{row-local} constraints: each source point's update depends only on its own conditional.
NC-OT introduces a \emph{global} coupling because every column involves the total preserved mass~$S$, which depends on the entire plan. This coupling requires the Newton step we develop.
NC-OT can be cast as a min-cost flow with non-unit gain factors~\citep{ahuja1993network}, but standard algorithms (push-relabel, network simplex) assume unit gains and, more fundamentally, exploit \emph{flow-conservation locality}: each node's balance depends only on incident edges. 
In NC-OT the target constraints are globally coupled: every column involves the total preserved mass~$S$, which depends on the \emph{entire} plan. This breaks flow-conservation locality.

 \section{Background}\label{sec:background}

\paragraph{Optimal transport.}
Given discrete distributions $\mu \in \R^N_+$ and $\nu \in \R^M_+$ with $\sum_i \mu_i = \sum_j \nu_j = 1$, and a cost matrix $C \in \R^{N \times M}$, the discrete OT problem~\citep{monge1781memoire,kantorovich1942translation,peyre2019computational} is
\begin{equation}\label{eq:ot}
    \min_{\pi \ge 0} \langle C, \pi \rangle
    \quad \text{subject to}\quad \pi \mathbf{1} = \mu,\quad \pi^\top \mathbf{1} = \nu.
\end{equation}
Problem~\eqref{eq:ot} is the discrete Kantorovich relaxation~\citep{kantorovich1942translation}; the infinite-dimensional formulation optimizes over couplings of probability measures, but all applications in this paper involve discrete distributions supported on finitely many points, so~\eqref{eq:ot} and its non-conservative extension~\eqref{eq:nc-ot} are the natural objects. The constraints $\pi \mathbf{1} = \mu$ and $\pi^\top \mathbf{1} = \nu$ conserve mass: every unit leaving a source arrives at a destination.
General purpose LP solvers (simplex, interior point) apply directly but scale super-quadratically in $N$.
For problems going beyond a few hundred variables, the dominant practical approach is rooted in entropic regularization (discussed below), which transforms the LP into a smooth, strictly convex program that is amenable to fast matrix-scaling iterations~\citep{cuturi2013sinkhorn,altschuler2017near}.

\paragraph{Non-conservative optimal transport.}
In many applications mass is lost during transport: goods spoil, signals attenuate, or transaction costs erode value.
NC-OT~\citep{kovacova2025non} introduces a \emph{preservation map} $m_{ij} \in [0,1]$ specifying the fraction of mass surviving the transfer from source~$i$ to destination~$j$.
The source marginal is matched exactly, while the target is matched \emph{in shape}: the arriving mass, after losses, is distributed as~$\nu$.
For $N$ source nodes and $M$ destination nodes, augmented with a sink node~$0$, the NC-OT problem minimizes transport cost subject to source and target balance:%
\begin{align}
    &\min_{\pi \ge 0}\; \textstyle\sum_{i=1}^{N} \sum_{j=0}^{M} c_{ij}\,\pi_{ij} \notag\\
    &\text{subject to}\quad \textstyle\sum_{j=0}^{M} \pi_{ij} = \mu_i, & i = 1,\dots,N, \label{eq:nc-ot}\\
    &\phantom{\text{subject to}}\quad \textstyle\sum_{i=1}^{N} m_{ij}\,\pi_{ij} = \nu_j\,S(\pi), &j = 1,\dots,M, \notag
\end{align}
where $S(\pi) := \sum_{i=1}^{N}\sum_{j=1}^{M} m_{ij}\,\pi_{ij}$ is the total preserved mass, and sink edges carry cost $c_{i0} \ge 0$.
This is not a free parameter: summing target balance over~$j$ and using $\sum_{j=1}^{M}\nu_j = 1$ recovers the definition of~$S(\pi)$, so no separate preserved-mass constraint is needed.
The sink column absorbs unallocated source mass as a residual: $\pi_{i0} = \mu_i - \sum_{j=1}^{M}\pi_{ij}$.
The total non-arriving mass $1-S$ decomposes into mass sent to the sink (never dispatched) plus mass dissipated in transit: $\sum_{i=1}^{N}\pi_{i0} + \sum_{i=1}^{N}\sum_{j=1}^{M}(1 - m_{ij})\,\pi_{ij} = 1 - S$.
In the sequel, bare summations $\sum_i$ run over sources $\{1,\dots,N\}$, $\sum_j$ over destinations $\{1,\dots,M\}$, and $\sum_{ij}$ over $\{1,\dots,N\}\times\{1,\dots,M\}$.

Balanced OT~\eqref{eq:ot} is recovered when $m \equiv 1$ and the sink is disallowed (or $S=1$ is imposed separately). With a free sink, $m\equiv1$ alone does not force $S=1$.
The total preserved mass $S(\pi)$ is \emph{endogenous}, meaning it is determined by the plan itself rather than fixed before optimization. This distinguishes NC-OT from both standard OT and partial transport~\citep{caffarelli2010free,chapel2020partial}.

The sink node escapes the target constraint entirely, making the total disposed mass a free decision variable; when all mass must be routed (e.g., MoE token assignment), the sink can be dropped.

In the special case $c_{ij} = 1 - m_{ij}$, minimizing cost is equivalent to maximizing $S(\pi)$ (\cref{sec:app-cflp}); in general, cost and preservation are distinct and the cost-optimal plan sacrifices preservation to avoid expensive edges (\cref{sec:app-cost-vs-preservation}).\looseness-1

\begin{table}[ht]
\centering
\caption{Structural hierarchy of the preservation map and its effect on the column update.
The plan form $\pi_{ij}^\star \propto u_i K_{ij} v_j^{m_{ij}}$ is always known analytically; what varies is whether $v_j$ admits a closed-form update or requires Newton iteration.
\textit{Balanced} ($m\equiv 1$) and \textit{destination-only} ($m_{ij}=m_j$) admit closed-form $v_j$ updates; \textit{separable} ($m_{ij}=m'_i m_j$) and \textit{general} $m_{ij}$ both require coupled Newton updates, since product structure does not remove the endogenous-mass and dual-consistency coupling.
When $c=1-m$, the LP collapses to an $O(N{+}M)$ threshold problem (\cref{sec:app-cflp}).}
\label{tab:hierarchy-small}
\vspace{2pt}
\renewcommand{\arraystretch}{1.25}
\scalebox{0.88}{
\begin{tabular}{@{}lll@{}}
\toprule
\textbf{Structure of $m$} & \textbf{Plan form} & \textbf{$v_j$ update} \\
\midrule
$m \equiv 1$ (balanced) & $u_i K_{ij} v_j$ & closed form \\
$m_{ij} = m_j$ (dest.-only) & $u_i K_{ij} v_j^{m_j}$ & closed form \\
$m_{ij} = m'_i m_j$ (sep.) & $u_i K_{ij} v_j^{m'_i m_j}$ & Newton \\
general $m_{ij}$ & $u_i K_{ij} e^{m_{ij}(\cdots)/\eps}$ & Newton \\
\bottomrule
\end{tabular}}
\vspace{-5pt}
\end{table}

\paragraph{Entropic regularization.}
Adding an entropic penalty $\eps \sum_{ij} \pi_{ij}(\log \pi_{ij} - 1)$ to the objective in~\eqref{eq:ot} makes the problem strictly convex and yields a factorized optimum $\pi_{ij}^\star = u_i K_{ij} v_j$ with $K_{ij} = e^{-C_{ij}/\eps}$~\citep{cuturi2013sinkhorn}.
The factorization is what makes Sinkhorn fast: row and column constraints decouple into independent normalizations $u_i \leftarrow \mu_i / \sum_j K_{ij} v_j$ and $v_j \leftarrow \nu_j / \sum_i u_i K_{ij}$, each costing $O(NM)$~\citep{sinkhorn1964relationship,cuturi2013sinkhorn}.
Convergence is linear in $1/\eps$~\citep{altschuler2017near}, and the unregularized LP~\eqref{eq:ot} is recovered as $\eps \to 0$.

Applying entropic regularization to NC-OT~\eqref{eq:nc-ot} breaks the rank-one factorization and column independence: the chain rule through~$S(\pi)$ introduces an edge-dependent exponent on $v_j$, and a dual consistency constraint $\sum_j \nu_j \log v_j = 0$ emerges as a binding structural requirement rather than a gauge freedom.
\Cref{sec:method} develops \algo, which addresses both difficulties.\looseness-1

\begin{figure}[t]
    \centering
    \begin{subfigure}[t]{0.48\linewidth}
        \centering
        \includegraphics[width=\linewidth]{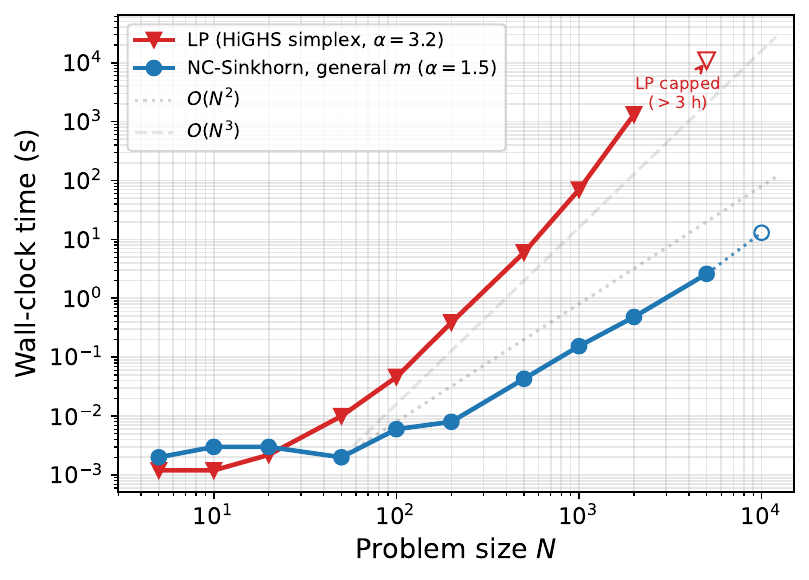}
    \end{subfigure}\hfill
    \begin{subfigure}[t]{0.48\linewidth}
        \centering
        \includegraphics[width=\linewidth]{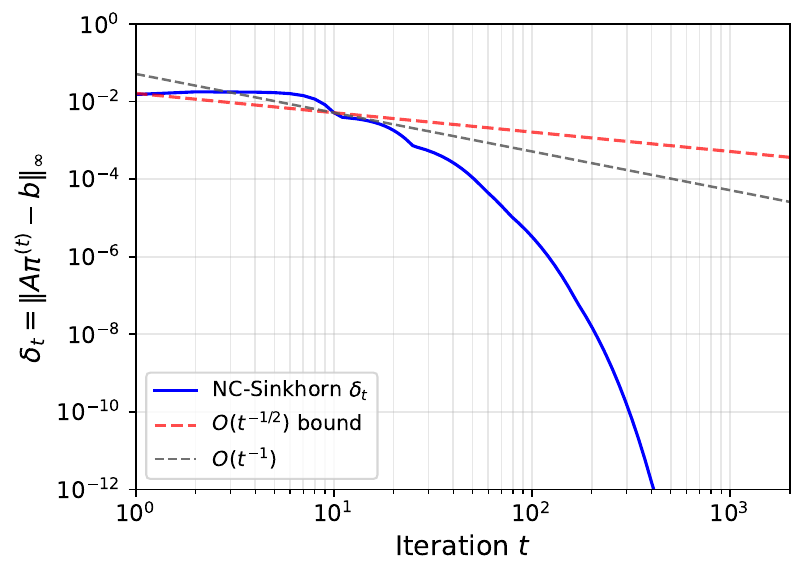}
    \end{subfigure}
    \caption{Empirical performance of \algo ($\varepsilon = 0.01$).
    \textbf{(a)}~Wall-clock time vs.\ problem size~$N$ for the algorithm-scaling experiment in \cref{tab:scaling-full}: NC-Sinkhorn with general $m$ scales as $N^{1.5}$ vs.\ $N^{3.2}$ for HiGHS simplex~\citep{huangfu2018parallelizing} over the common measured range $N\in[100,1000]$. At $N{=}5{,}000$, LP exceeds the 3-hour cap while NC-Sinkhorn finishes in $2.6$\,s at fixed $\eps=0.01$, a lower-bound speedup above $4{,}100\times$. The open NC-Sinkhorn marker and dotted segment denote its extrapolated $N{=}10{,}000$ value. The separable and general runs use pure-product and dense-random preservation maps, respectively, neither with the diagonal override of the tax instances.
    \textbf{(b)}~Feasibility residual $\delta_t := \|A\pi^{(t)}-b\|_\infty$ vs.\ outer iteration~$t$, where $A\pi = b$ encodes the row-marginal and column-preservation constraints (\cref{sec:convergence}). The empirical decay is geometric ($\delta_t \approx C\rho^t$, $\rho{\approx}0.95$); \cref{thm:deployed-main} gives a problem-dependent dual-gap rate for the safeguarded variant, not a prediction of this measured $\rho$.}
    \label{fig:convergence-rate}
    \vspace{-6pt}
\end{figure}

 \section{\algo: Sinkhorn for Non-Conservative OT}\label{sec:method}

We derive the plan structure of entropically regularized NC-OT, identify a dual consistency constraint unique to the non-conservative setting, and show how to enforce it via a coupled Newton step that yields the \algo iteration (Algorithm~\ref{algo:nc-sinkhorn}).

\subsection{Plan Derivation and the Coupled Newton Iteration}\label{sec:plan-derivation}

Adding an entropic regularizer $\eps \sum_{i=1}^{N}\sum_{j=0}^{M} \pi_{ij}(\log \pi_{ij} - 1)$, including the sink, to the NC-OT objective and forming the Lagrangian with multipliers $f_i$ (source), $g_j$ (target), and the chain rule through $S(\pi) = \sum_{ij} m_{ij}\pi_{ij}$ (see \cref{sec:app-plan-derivation} for the full derivation), the first-order conditions for $j \in \{1,\dots,M\}$ yield
\begin{equation}\label{eq:nc-plan}
    \pi_{ij} = u_i\, K_{ij}\, \exp\!\Bigl(\frac{m_{ij}(g_j - G)}{\eps}\Bigr),\quad u_i := e^{f_i/\eps},\quad K_{ij} := e^{-c_{ij}/\eps},\quad G := \textstyle\sum_l g_l \nu_l.
\end{equation}
For the sink node, $\pi_{i0} = u_i K_{i0}$ since sink edges do not contribute to $S$.
In balanced OT ($m \equiv 1$), the plan reduces to $u_i K_{ij} v_j$ and row/column updates decouple. In NC-OT, the exponent carries an $m_{ij}$-dependent power, which breaks the rank-one structure.
Defining $v_j := \exp((g_j - G)/\eps)$, the plan becomes $\pi_{ij} = u_i K_{ij} v_j^{m_{ij}}$. The exponent $m_{ij}$ couples $v_j$ with the source index $i$, so $v_j$ cannot be factored out of the row sum.

This coupling has a second, more subtle consequence.\label{sec:dual-consistency}
From the definition of $v_j = \exp((g_j - G)/\eps)$, any valid dual must satisfy
\begin{equation}\label{eq:dual-consistency}
    \textstyle \sum_j \nu_j \log v_j = \frac{1}{\eps} \sum_j \nu_j  (g_j - G) = 0.
\end{equation}
In balanced Sinkhorn, the shift $\log v_j \to \log v_j + \delta$ is absorbed by $u_i \to u_i e^{-\delta}$ (a harmless gauge freedom).
In NC-OT a shift of $\ell$ is not the constant-shift gauge of $g$: the latter leaves $\ell$ unchanged. Shifting $\ell$ by $\delta\mathbf{1}$ instead multiplies real-edge masses by $e^{m_{ij}\delta}$ while leaving the sink factor unchanged. With positive sink kernels, no change of the row scalings can preserve the full plan when a real edge has $m_{ij}>0$ (\cref{lem:gauge}). The usual balanced-Sinkhorn compensation applies when the sink is absent. With the non-rank-one plan~\eqref{eq:nc-plan} and the dual domain~\eqref{eq:dual-consistency}, the iterates of \algo alternate as:\label{sec:coupled-newton}
\begin{enumerate}[leftmargin=.4cm,itemsep=.05cm]
    \item \textbf{Row update} (closed form): $u_i \leftarrow \mu_i / \bigl[\sum_j K_{ij} v_j^{m_{ij}} + K_{i0}\bigr]$.
    \item \textbf{Column update} (coupled Newton): solve for $\ell_j := \log v_j$, $j = 1,\dots,M$.
\end{enumerate}

\begin{algorithm}[t]
\caption{\algo}
\label{algo:nc-sinkhorn}
\begin{algorithmic}[1]
    \State \textbf{Input:} $\mu, \nu, K, m, \eps$, outer tol.\ $\tau$, inner tol.\ $\tau_{\mathrm{in}}$, inner cap $T$, Armijo $(\beta,\sigma)=(\tfrac12,10^{-4})$
    \State $u \leftarrow \mathbf{1}_N,\; \ell \leftarrow \mathbf{0}_M$ \Comment{$\ell \in H := \{\ell : \nu^\top \ell = 0\}$}
    \Repeat \Comment{outer Sinkhorn loop}
        \State $u_i \leftarrow \mu_i / [\sum_j K_{ij} e^{m_{ij}\ell_j} + K_{i0}]$ \Comment{row update (exact)}
        \State $f_i \leftarrow \eps\log u_i$
        \For{$t = 1$ to $T$} \Comment{coupled column Newton (inner loop)}
            \State $C_j \leftarrow \sum_i m_{ij} u_i K_{ij} e^{m_{ij}\ell_j}$;\quad $S \leftarrow \sum_j C_j$;\quad $F_j \leftarrow C_j - \nu_j S$
            \State \textbf{if} $\max_j|F_j|=0$ \textbf{or} $(t>1\ \textbf{and}\ \max_j |F_j| / S < \tau_{\mathrm{in}})$ \textbf{then break}
            \State $\Delta\ell \leftarrow$ coupled Newton direction~\eqref{eq:SM-step} \Comment{$\nu^\top\Delta\ell = 0$}
            \State $s \leftarrow \max\{\beta^k : \mathcal{D}(f,\ell+\beta^k\Delta\ell) \ge \mathcal{D}(f,\ell) + \sigma\beta^k \nabla_\ell\mathcal{D}^\top\Delta\ell\}$ \Comment{Armijo}
            \State $\ell \leftarrow \ell + s\,\Delta\ell$
        \EndFor
        \State Recompute $\pi_{ij}=u_iK_{ij}e^{m_{ij}\ell_j}$, $\pi_{i0}=u_iK_{i0}$, $C_j=\sum_i m_{ij}\pi_{ij}$, and $S=\sum_jC_j$
    \Until{$\max\bigl(\|\pi\mathbf{1}-\mu\|_\infty,\ \max_j|C_j-\nu_j S|\bigr) \le \tau$ on the current plan}
    \State \textbf{return} $\pi_{ij} = u_i K_{ij} e^{m_{ij} \ell_j}$, $\pi_{i0}=u_iK_{i0}$, $S$
\end{algorithmic}
\end{algorithm}

The column equations are $F_j(\ell) := C_j - \nu_j S = 0$ for $j = 1,\dots,M$, where $C_j = \sum_i m_{ij} u_i K_{ij} e^{m_{ij}\ell_j}$ and $S = \sum_j C_j$.
Since $\sum_j F_j \equiv 0$, only $M{-}1$ equations are independent; adding~\eqref{eq:dual-consistency} restores $M$ equations in $M$ unknowns.

The Jacobian of $F$ is $J = D - \boldsymbol{\nu}\boldsymbol{\phi}'^\top$, with the $M$-th row replaced by $\boldsymbol{\nu}^\top$ for the augmented system, where $D = \mathrm{diag}(\phi'_j)$ and $\phi'_j = \sum_i m_{ij}^2 u_i K_{ij} e^{m_{ij}\ell_j}$.
The residual Jacobian is a singular rank-one update of a diagonal. Adding the consistency equation permits an $O(M)$ structured elimination, rather than a direct inverse of that singular matrix (\cref{sec:app-sm-derivation}):
\begin{align}\label{eq:SM-step}
    \Lambda &= \frac{\sum_j \nu_j F_j / \phi'_j - \sum_j \nu_j \ell_j}{\sum_j \nu_j^2 / \phi'_j}, \quad
    \Delta \ell_j = \frac{-F_j + \nu_j \Lambda}{\phi'_j}.
\end{align}
The per-iteration cost is $O(NM)$, dominated by evaluating the $M$ column residuals, each a sum over $N$ sources; each Armijo trial costs one more $O(NM)$ evaluation of the dual~$\mathcal{D}$ (\cref{sec:convergence}).
The stopping rule checks \emph{both} the row and the column residuals of the plan that is returned.
Once warm-started, a \emph{single} inner Newton step already reaches machine precision (\cref{tab:newton-residual}), and the Armijo safeguard is almost never active: along the solver trajectories of \cref{sec:app-dual-ascent} the unit step was accepted in all but one run, and iteration counts changed by at most $2\%$.

\begin{figure}[t]
\centering
\includegraphics[width=\linewidth]{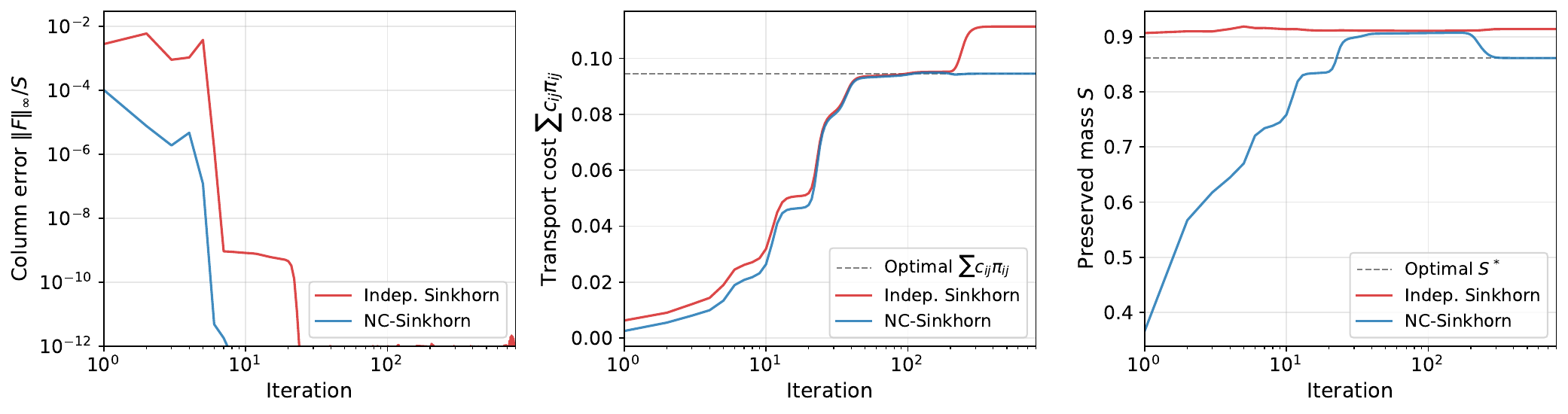}
\caption{\algo vs.\ independent column Newton ($N{=}15$, $\eps{=}0.01$).
\textbf{(a)}~Both solvers drive column error to zero, but the independent solver (red) converges to a \emph{wrong} fixed point. 
\textbf{(b)}~Transport cost: the independent solver forces mass through expensive routes, producing an $18\%$ gap versus the CVXPY optimum (blue).
\textbf{(c)}~Preserved mass $S$: the independent solver converges to $S{=}0.914$ vs.\ $S^\star{=}0.861$ ($6\%$ error).
Without dual consistency, the iteration drifts toward high-$m$ routes that preserve more mass but at higher cost, an artifact with no analogue in balanced Sinkhorn.}
\label{fig:convergence}
\end{figure}

A natural simplification is to drop the dual consistency constraint~\eqref{eq:dual-consistency} and solve each column independently, removing the rank-one coupling and letting the $M$ Newton equations decouple.
However, this \emph{independent} iteration converges to a wrong fixed point.
\Cref{fig:convergence} illustrates the failure on an $N{=}15$ instance ($\eps{=}0.01$): both solvers drive column residuals to zero (\cref{fig:convergence}a), yet the independent solver converges to $S = 0.914$ instead of the optimal $S^\star = 0.861$ (a $6\%$ error) and incurs $18\%$ higher transport cost (\cref{fig:convergence}b,c).
The coupled Newton resolves this by enforcing $\sum_j \nu_j \ell_j = 0$ at each step via the Sherman--Morrison update~\eqref{eq:SM-step}, matching the CVXPY optimum to six digits.
\Cref{tab:validation} quantifies this across $\eps \in \{0.05, 0.01, 0.005\}$ ($N{=}10$): \algo matches the interior-point solution to $\|\pi - \pi^\star\|_\infty < 4 \times 10^{-6}$, while Independent Sinkhorn converges to the wrong fixed point.%

\begin{table}[t]
\centering
\caption{Distance to the interior-point optimum ($N=10$, tol.~$10^{-9}$). Entries report \algo~/ Independent Sinkhorn; lower is better.}
\label{tab:validation}
\vspace{1pt}
\scriptsize
\setlength{\tabcolsep}{5pt}
\begin{tabular}{@{}r rrr@{}}
\toprule
$\varepsilon$ & $|S-S^\star|$ & $\|\pi-\pi^\star\|_\infty$ & $|\mathrm{obj}-\mathrm{obj}^\star|$ \\
\midrule
0.05  & $\mathbf{2.3{\times}10^{-6}}~/~1.7{\times}10^{-2}$ & $\mathbf{3.7{\times}10^{-6}}~/~3.6{\times}10^{-3}$ & $\mathbf{2.8{\times}10^{-10}}~/~7.2{\times}10^{-5}$ \\
0.01  & $\mathbf{5.2{\times}10^{-7}}~/~3.0{\times}10^{-2}$ & $\mathbf{2.2{\times}10^{-6}}~/~1.9{\times}10^{-2}$ & $\mathbf{1.7{\times}10^{-10}}~/~1.5{\times}10^{-4}$ \\
0.005 & $\mathbf{1.5{\times}10^{-6}}~/~2.3{\times}10^{-2}$ & $\mathbf{2.2{\times}10^{-6}}~/~2.0{\times}10^{-2}$ & $\mathbf{7.2{\times}10^{-10}}~/~1.8{\times}10^{-4}$ \\
\bottomrule
\end{tabular}
\vspace{-4pt}
\end{table}
\subsection{Convergence}\label{sec:convergence}
\paragraph{Dual formulation.}
Write $\ell_j := \log v_j = (g_j-G)/\eps$ and $\ell_0 := 0$ for the sink. Minimizing the Lagrangian over $\pi$ gives the dual
\begin{equation}\label{eq:dual-main}
    \mathcal{D}(f,\ell) = \mu^\top f - \eps\textstyle\sum_{i=1}^{N}\sum_{j=0}^{M}\pi_{ij}(f,\ell),
    \qquad \pi_{ij}(f,\ell) = e^{(f_i-c_{ij})/\eps + m_{ij}\ell_j},
\end{equation}
to be maximized over $X := \R^N\times H$, $H := \{\ell\in\R^M : \nu^\top\ell = 0\}$.
Shifting $g\mapsto g+\kappa\mathbf{1}$ leaves the plan and dual unchanged; the reduced coordinates remove this gauge. Dual consistency~\eqref{eq:dual-consistency} specifies the domain $H$, where stationarity gives $C_j=\nu_jS$. The derivation and sink-aware domain discussion are in \cref{sec:app-dual-ascent,lem:gauge}.
With exact column solves, the \algo iteration alternates I-projections under the generalized KL divergence onto the row and column constraint sets
\begin{equation}\label{eq:constraint-families-main}
\begin{aligned}
    \mathcal{R} &:= \bigl\{\pi \ge 0 : \textstyle\sum_{j=0}^{M} \pi_{ij} = \mu_i,\; \forall\, i\bigr\}, \quad
    \mathcal{C} &:= \bigl\{\pi \ge 0 : \textstyle\sum_i m_{ij}\pi_{ij} = \nu_j S(\pi),\; \forall\, j\bigr\},
\end{aligned}
\end{equation}
where $S(\pi) = \sum_{ij} m_{ij}\pi_{ij}$; both sets are linear in~$\pi$.
Writing the combined constraints as $A\pi = b$ with $A \in \R^{(N+M) \times N(M+1)}$ and $b = (\mu_1,\dots,\mu_N,0,\dots,0)^\top$, the entropic NC-OT problem is $\min_{\pi \ge 0} \mathrm{KL}(\pi\|\xi)$ s.t.\ $A\pi = b$, with $\xi_{ij} := e^{-c_{ij}/\eps}$.

\begin{theorem}[Convergence of \algo]\label{thm:convergence-main}
Suppose the coupled Newton column update~\eqref{eq:SM-step} is run to convergence at each outer step.
Then $\pi^{(t)} \to \pi^\star := \arg\min_{\pi\in\mathcal{R}\cap\mathcal{C}} \mathrm{KL}(\pi\|\xi)$, the unique entropic NC-OT optimum.
\end{theorem}
This follows from the Csisz\'ar--Bregman alternating-projection theorem~\citep{bregman1967relaxation,csiszar1975divergence}, since $\mathcal{R}$ and $\mathcal{C}$ are convex sets with non-empty intersection (proof in \cref{sec:app-convergence}). %
For finite inner solves, we obtain the following safeguarded result.

\begin{theorem}[Convergence with safeguarded finite Newton steps]\label{thm:deployed-main}
Under the positive-data, finite-cost assumptions of \cref{lem:dual-coercive}, consider Algorithm~\ref{algo:nc-sinkhorn} with exact row updates and at least one Armijo-safeguarded exact constrained Newton step per nonstationary column block. In exact arithmetic, without clipping or outer termination, $x^{(t)}=(f^{(t)},\ell^{(t)})$ converges to the unique dual maximizer on $X$ and $\pi^{(t)}\to\pi^\star$. The dual is nondecreasing and its gap converges geometrically, with a problem-dependent contraction factor. Full conditions and proof are in \cref{par:finite-newton-assumptions,sec:app-dual-ascent}.
\end{theorem}
\paragraph{Scope.}
\Cref{thm:convergence-main} assumes exact column solves; \cref{thm:deployed-main} allows a finite inner cap with the stated safeguards. A positive outer tolerance gives approximate termination through the same-plan residual check. The latter theorem does not cover unsafeguarded or approximate Newton directions, nor identify the empirical rate's dependence on $\eps$. The $O(\delta^{-2})$ bound in \cref{sec:app-omd-rate} applies to the sequential variant, not Algorithm~\ref{algo:nc-sinkhorn}.

\section{Experiments}\label{sec:experiments}

We evaluate \algo on two application domains: portfolio rebalancing with transaction costs and Mixture-of-Experts token routing. The experiments separate two contributions: NC-OT supplies the hard arrived-mass and quality-weighted constraints, while \algo makes those constrained problems scalable. Comparisons with unregularized LP test formulation fidelity; comparisons with alternative routers test the value of the NC-OT constraints.\looseness-1

\subsection{Portfolio Rebalancing with Frictions}\label{sec:portfolio}

Selling a unit of asset~$i$ at bid price $P_i^b$ and buying asset~$j$ at ask price $P_j^a$ preserves a fraction $m_{ij} = (P_i^b/q_i)(q_j/P_j^a)$ of value, where $q_i$ is a reference price, capturing bid--ask spread loss.
This preservation map is separable ($m_{ij} = m'_im_j$) off the diagonal; holding positions retain full value ($m_{ii}=1$), which generally breaks the product form, and the coupled solver takes the full matrix.
The transport cost $c_{ij}$ additionally includes capital-gains tax that depends on the source asset's embedded gains but not on the destination, creating a genuine $c \ne 1-m$ separation (see \cref{sec:app-cost-vs-preservation}).
All marginals are Dirichlet-distributed (details including data generation are in \cref{sec:app-portfolio-data}).

For scaling, we benchmark \algo vs.\ HiGHS LP (dual simplex)~\citep{huangfu2018parallelizing} on measured instances from $N = 5$ to $5{,}000$ ($\eps = 0.01$, tol.\ $10^{-9}$) and report an NC-Sinkhorn power-law extrapolation at $N = 10{,}000$.
\cref{fig:convergence-rate}a (full tables and exponent-fit protocol in \cref{sec:app-scaling-data}) shows general-$m$ Sinkhorn scales as $N^{1.5}$ vs.\ $N^{3.2}$ for LP simplex over the common measured range $N\in[100,1000]$.
The $607\times$ ratio of the separable-structure ablation ($1968$\,s LP vs.\ $3.2$\,s at $N{=}5{,}000$, \cref{tab:separable-lp}) is a fixed-regularization timing, not a matched-accuracy speedup: on that input the optimal LP cost is $2.7\times10^{-5}$, while the plan at $\eps=0.01$ costs $1.0\times10^{-2}$. Under the algorithm-scaling setup both LP solvers exceed a 3-hour wall-clock cap at $N{=}5{,}000$ without finishing while \algo ends in seconds (\cref{tab:scaling-full}). We quote speedups only between numbers measured in the same setup. On the $N{=}5{,}000$ tax instance, \algo is $36\times$ and $12\times$ faster than an optimal HiGHS solve at matched $1\%$ and $0.1\%$ gaps, and over $600\times$ faster at a $3.8\%$ gap (\cref{sec:app-common-accuracy}).

\textbf{Closeness to the exact (unregularized) LP.}
Beyond speed, we measure how close the entropic \algo plan is to the exact NC-OT optimum on this portfolio problem (separable bid--ask $m$, tax cost $c\ne 1-m$). Let $\pi^\star$ be the exact \emph{unregularized} LP optimum and $\pi_\varepsilon$ the \algo plan. The arrived-allocation decision, which is the quantity a portfolio manager actually acts on, is the tracking error $\mathrm{TE}=\max_j|\hat\nu_j-\nu_j|$, where $\hat\nu_j = \tfrac{1}{S}\sum_i m_{ij}(\pi_\varepsilon)_{ij}$ is the realized arrived shape. Because the target-shape constraint is \emph{hard}, TE is at machine precision ($\le 10^{-14}$) for every $N$ and every $\varepsilon$ we tested (\cref{tab:lp-gap}): the decision is exact and $\varepsilon$-independent. The objective gap $\Delta_{\mathrm{obj}}=\langle c,\pi_\varepsilon\rangle-\langle c,\pi^\star\rangle$ shrinks by roughly an order of magnitude per $\varepsilon$ halving, reaching $\sim\!10^{-4}$ (relative ${<}1\%$) at $\varepsilon{=}0.002$. At the scales where the exact LP is affordable the two agree closely; the regime where \algo is \emph{necessary} is precisely large $N$, where the LP does not finish (\cref{tab:scaling-full}) yet the arrived allocation must still be matched exactly.

We also study multi-stage rebalancing where transaction costs alternate between liquid and illiquid regimes (\cref{fig:mpc}).
Jointly optimizing intermediate portfolios re-routes trades through cheap stages, reducing cost by up to $81\%$ over myopic planning; under stochastic rates, model predictive control (MPC) with look-ahead $H{=}5$ captures $79\%$ of the full-information oracle savings (\cref{sec:app-multistage}).

\subsection{Smarter Token Routing in Mixture-of-Experts}\label{sec:moe}

Sparse MoE models route each token to a few experts~\citep{shazeer2017outrageously,lepikhin2021gshard,fedus2022switch}. NC-OT treats routing as lossy: $m_{ij}\le1$ measures representation quality retained by sending token~$i$ to expert~$j$, while $\sum_i m_{ij}\pi_{ij}=\nu_jS$ imposes hard quality-weighted balance. NC-OT can improve MoE perplexity (or, \textit{PPL}) by balancing useful expert workload instead of merely sending each token to its highest-scoring Top-$k$ experts or balancing raw token counts via Balanced OT. Top-$k$ extraction preserves sparse computation. Balanced Sinkhorn~\citep{lewis2021base} balances counts but ignores quality; unbalanced top-$k$ may collapse experts, and expert-choice routing~\citep{zhou2022mixture} may orphan tokens.

We use NC-OT as a gradient-detached assignment step. For gate logits $z_{ij}=\mathbf{x}_i^\top\mathbf{w}_j$, each MoE layer sets $m_{ij}=\alpha+(1-\alpha)\operatorname{softmax}_j(z_{ij})$, $\nu_j=1/E$, and $c_{ij}=-z_{ij}$ shifted to have row minimum zero. The solve chooses expert indices; gradients flow through their softmax dispatch weights, not through the OT solver.

\textbf{Setup.}
We train a 4-layer Transformer-MoE on WikiText-103~\citep{merity2017pointer} (hidden dimension 256, 4 heads, FFN dimension 128), with top-2 MoE layers 2 and 4. The tied input/output embedding gives 15.2M parameters at $E=8$ and 31.1M at $E=128$. We vary only $E\in\{8,32,128\}$ and the router: NC-OT, Balanced OT ($m\equiv1$), raw Top-2, GShard top-2, or Switch. Both OT methods use $\varepsilon=0.1$, 10 outer iterations, and 5 inner Newton steps; Switch uses auxiliary-loss weight $0.01$ and capacity factor $1.25$. We report a parameter-free NC-OT default $\alpha=1-2/E$ and a tuned schedule; Balanced OT is tuned over $\varepsilon$, a smaller search space (\cref{tab:moe-tuning-budget}). All models train for 3,000 AdamW steps (lr $3\times10^{-4}$, cosine schedule, 1,000-step warmup, batch size 32), averaged over 3 seeds; we report validation perplexity (PPL; exponentiated mean next-token cross-entropy), with full search grids in \cref{sec:app-lm-details}.

\begin{table}[t]
\centering
\caption{WikiText-103 perplexity (PPL) at default, untuned settings (3 seeds, mean $\pm$ std). NC-OT uses $\alpha=1-2/E$; Balanced OT uses $m\equiv1$ and $\varepsilon=0.1$. \emph{Alive}: experts with $>0.1/E$ token share.}
\label{tab:lm-results}
\vspace{2pt}
\renewcommand{\arraystretch}{1.12}
\setlength{\tabcolsep}{5pt}
\begin{tabular}{@{}l cc cc cc@{}}
\toprule
& \multicolumn{2}{c}{$E{=}8$}
& \multicolumn{2}{c}{$E{=}32$}
& \multicolumn{2}{c}{$E{=}128$} \\
\cmidrule(lr){2-3}\cmidrule(lr){4-5}\cmidrule(lr){6-7}
\textbf{Method}
& \textbf{PPL\,$\downarrow$} & \textbf{Alive}
& \textbf{PPL\,$\downarrow$} & \textbf{Alive}
& \textbf{PPL\,$\downarrow$} & \textbf{Alive} \\
\midrule
NC-OT ($\alpha{=}1{-}2/E$)
  & $164.5{\scriptstyle\pm0.2}$ & 8/8
  & $153.4{\scriptstyle\pm0.7}$ & 32/32
  & $151.5{\scriptstyle\pm0.2}$ & 128/128 \\
Balanced OT ($\varepsilon{=}0.1$)
  & $163.9{\scriptstyle\pm1.1}$ & 8/8
  & $152.8{\scriptstyle\pm0.6}$ & 32/32
  & $152.0{\scriptstyle\pm0.5}$ & 128/128 \\
Top-2
  & $168.0{\scriptstyle\pm1.6}$ & 8/8
  & $164.2{\scriptstyle\pm1.0}$ & 19/32
  & $161.2{\scriptstyle\pm0.6}$ & 43/128 \\
Switch
  & $182.9{\scriptstyle\pm2.0}$ & 8/8
  & $185.8{\scriptstyle\pm1.3}$ & 32/32
  & $188.1{\scriptstyle\pm0.9}$ & 128/128 \\
\bottomrule
\end{tabular}
\vspace{-5pt}
\end{table}

\begin{table}[t]
\centering
\begin{minipage}[t]{0.48\textwidth}
\centering
\caption{\textbf{Matched exploration.} Fixed $\alpha=0.8$ across $E$ ($\varepsilon=0.1$, 3 seeds; 
$\Delta=$\,Bal.\ OT $-$ NC-OT, so 
$\Delta>0$ favors NC-OT).}
\label{tab:moe-crossover}
\vspace{1pt}
\setlength{\tabcolsep}{3pt}
\scalebox{0.86}{
\begin{tabular}{@{}r rr r@{}}
\toprule
$E$ & NC-OT & Bal.\ OT & $\Delta$ \\
\midrule
8   & $164.53{\scriptstyle\pm0.82}$ & $163.15{\scriptstyle\pm0.55}$ & $-1.4$ \\
32  & $153.31{\scriptstyle\pm0.51}$ & $152.49{\scriptstyle\pm0.23}$ & $-0.8$ \\
64  & $151.18{\scriptstyle\pm0.35}$ & $150.68{\scriptstyle\pm0.29}$ & $-0.5$ \\
128 & $151.52{\scriptstyle\pm0.13}$ & $152.04{\scriptstyle\pm0.52}$ & $+0.5$ \\
256 & $153.63{\scriptstyle\pm0.11}$ & $156.24{\scriptstyle\pm0.63}$ & $\mathbf{+2.6}$ \\
\bottomrule
\end{tabular}}
\end{minipage}\hfill
\begin{minipage}[t]{0.48\textwidth}
\centering
\caption{\textbf{Tuned settings} at $E=128$ (3 seeds). Search spaces differ (\cref{tab:moe-tuning-budget}). \emph{Exact plan}: the converged transport plan meets quality-weighted balance exactly; the 10-iteration router used in training leaves a residual, and executed Top-2 routing does not meet it (\cref{sec:app-lm-details}).}
\label{tab:moe-tuned}
\vspace{1pt}
\setlength{\tabcolsep}{3pt}
\scalebox{0.82}{
\begin{tabular}{@{}l r l@{}}
\toprule
Method & PPL\,$\downarrow$ & balance \\
\midrule
GShard ($\lambda=0.01$) & $154.2{\scriptstyle\pm0.3}$ & soft \\
Top-2                  & $161.2{\scriptstyle\pm0.6}$ & none \\
Balanced OT (default) & $152.0{\scriptstyle\pm0.4}$ & hard \\
Balanced OT (tuned) & $150.9{\scriptstyle\pm0.7}$ & hard \\
NC-OT (default) & $151.5{\scriptstyle\pm0.2}$ & hard, exact plan \\
NC-OT (tuned)   & $\mathbf{148.5}{\scriptstyle\pm0.2}$ & hard, exact plan \\
\bottomrule
\end{tabular}}
\end{minipage}
\vspace{-5pt}
\end{table}

\textbf{Results.}
At the default, untuned settings (\cref{tab:lm-results}) NC-OT and Balanced OT are \emph{statistically indistinguishable} across $E\in\{8,32,128\}$ (within $0.5$ PPL, inside seed error): the parameter-free $\alpha{=}1{-}2/E$ heuristic sits on a plateau, so we do not claim a perplexity win here.
Both OT methods dramatically outperform Top-2 and Switch.
Top-2 suffers from expert collapse, retaining only 19/32 experts at $E{=}32$ and 43/128 at $E{=}128$ and wasting model capacity.
Switch keeps all experts alive via its auxiliary loss but at a steep quality cost (183--188 PPL, 18--37 points worse than the OT methods, with the gap growing with $E$). Its PPL \emph{degrades} as $E$ grows, showing that forcing uniform load \emph{without} accounting for token--expert affinity hurts the model.

Two further comparisons separate NC-OT from Balanced OT where the default table cannot.
First, \textbf{matched exploration} (\cref{tab:moe-crossover}): holding $\alpha$ \emph{fixed and equal} across expert counts removes the confound between $E$ and the $\alpha{=}1{-}2/E$ schedule, and under this apples-to-apples condition NC-OT's advantage grows monotonically with $E$, from a slight deficit at $E{\le}64$ to $+0.5$ at $E{=}128$ and $\mathbf{+2.6}$ PPL at $E{=}256$ (with NC-OT's seed variance simultaneously shrinking $0.82{\to}0.11$). Since $\alpha$ is constant, this is a property of the NC-OT mechanism, not the schedule.
Second, \textbf{tuning} (\cref{tab:moe-tuned}): searching $\varepsilon$ improves Balanced OT to a best of $150.9$, and tuned NC-OT reaches $148.5$, $2.4$ PPL lower, with a larger search space ($\alpha$ and warmup; \cref{tab:moe-tuning-budget}), while the GShard top-2 + auxiliary-loss baseline (the standard strong balanced router) trails both at $154.2$.
Without alpha warmup ($\alpha{=}0.95$, 3 seeds), NC-OT reaches $151.43\pm1.15$ versus $152.17\pm0.87$ for Balanced OT; training-time measurements of the executed Top-2 routing are in \cref{sec:app-lm-details}.
Perplexity is a \emph{token-averaged} metric, so where both methods route the bulk of tokens identically and differ only on the tail, averaging dilutes the effect; the quantities NC-OT is designed to control are \emph{extremal}, and there the two are not close.
On a synthetic routing study with known block-diagonal affinity (\cref{sec:app-moe-synthetic}), the NC-OT plan delivers \emph{exact} quality-weighted load balance ($0.000$ imbalance) with higher worst-expert accuracy ($0.983$ vs.\ Balanced OT's $0.896$) and full effective throughput at a fixed per-expert budget ($100\%$ vs.\ $99.6\%$, vs.\ $81.4\%$ for Top-1); over a multi-step simulation the gap compounds (worst-expert $0.997$ vs.\ $0.71$, while Top-1 collapses). We treat the exact balance as a \emph{guarantee} of the constrained solve, not an empirical result, so we do not headline it.

\textbf{Batched vs.\ single-token routing.}
The quality-weighted balance constraint $\sum_i m_{ij}\pi_{ij}=\nu_j S$ is a \emph{batch-level} property, well-defined over any token batch; we apply the identical coupled batched solve at training and evaluation, so no separate inference path is needed for batched serving. For true single-token serving (one input, no batch to balance across) the constraint is undefined, and one falls back to the learned top-$k$ gate (or a cached routing map), exactly as Switch/GShard do at inference. This is cheap, since the gate and preservation map are already learned.

\textbf{Structural certificate.}
To verify the balance gap is structural, we solve the NC-OT LP exactly (CVXPY/Clarabel, 5 seeds; \cref{fig:lp-feasibility}): the LP cost is a hard floor that Top-$k$ methods fall below, certifying that their lower cost comes from violating QW-balance.
Full seven-method synthetic breakdowns (128 token types, 16 experts, 4 specialization blocks) and the multi-step dynamics are in \cref{sec:app-moe-synthetic,sec:app-dynamics}.

\paragraph{Additional results.}
\Cref{sec:app-convergence-rate} verifies linear convergence of \algo across $\varepsilon \in \{0.001,\dots,0.1\}$ and fits the spectral-gap scaling $(1{-}\rho)\propto\varepsilon^{1.84}$; \cref{sec:app-scaling-data} gives full scaling tables.
Detailed synthetic MoE breakdowns, routing heatmaps, and expert learning dynamics appear in \cref{sec:app-moe-synthetic,sec:app-dynamics}; multi-stage experiment tables are in \cref{sec:app-multistage}.
 \section{Conclusion}\label{sec:conclusion}

We introduced \algo, a Sinkhorn-type solver for edge-dependent mass dissipation.
Its coupled column Newton step enforces the NC-OT dual consistency constraint via Sherman--Morrison in $O(NM)$ per iteration; without this coupling, the iteration converges to a wrong fixed point.
We proved convergence to the unique entropic optimum through alternating KL I-projections (\cref{thm:convergence-main}) and identified structural regimes culminating in an $O(N{+}M)$ closed form when $m$ is separable and $c=1-m$.
Experiments confirm $O(N^2)$ per-iteration scaling; at $N{=}5{,}000$, \algo is over $600\times$ faster than an optimal LP solve at a $3.8\%$ objective gap, and $36\times$ and $12\times$ faster at matched $1\%$ and $0.1\%$ gaps; in MoE routing, the converged NC-OT transport plan is exactly quality-weighted balanced, and NC-OT improves over capacity-capped, expert-choice, and balanced-Sinkhorn baselines.

\paragraph{Limitations and future work.}
The framework assumes known~$m$; learning it under uncertainty remains open. Entropic plans are dense, although quadratic regularization yields sparse plans with the same column coupling (\cref{sec:app-quadratic}). The linear rate of \cref{thm:deployed-main} has a problem-dependent constant; an explicit bound in terms of $\eps$, $N$, $M$ (as known for balanced Sinkhorn) is open.\looseness-1

\label{endofmaintext}

\clearpage

\section*{AI Use Statement}
\label{sec:ai-use}
Generative AI tools were used to assist with code implementation and debugging and manuscript editing and organization. The authors formulated and verified the reported numerical and mathematical claims, reviewed all AI-assisted work, and take responsibility for the final content of the paper.

\section*{Acknowledgments}
We thank Rob Otter for his executive support on this project. We also thank Martin Laskowski, Karthik Muthukumar, and Ravi Pagaria from 55-IP, AM, JPMorganChase for helpful discussions on tax-aware portfolio rebalancing. We further acknowledge our colleagues at the Global Technology Applied Research center of JPMorganChase.

\section*{Disclaimer}
This paper was prepared for informational purposes by the Global Technology Applied Research center of JPMorgan Chase \& Co. This paper is not a merchandisable/sellable product of the Research Department of JPMorgan Chase \& Co. or its affiliates. Neither JPMorgan Chase \& Co. nor any of its affiliates makes any explicit or implied representation or warranty and none of them accept any liability in connection with this paper, including, without limitation, with respect to the completeness, accuracy, or reliability of the information contained herein and the potential legal, compliance, tax, or accounting effects thereof. This document is not intended as investment research or investment advice, or as a recommendation, offer, or solicitation for the purchase or sale of any security, financial instrument, financial product or service, or to be used in any way for evaluating the merits of participating in any transaction.

\bibliographystyle{plainnat}
\bibliography{refs}

\begin{thebibliography}{38}
\providecommand{\natexlab}[1]{#1}
\providecommand{\url}[1]{\texttt{#1}}
\expandafter\ifx\csname urlstyle\endcsname\relax
  \providecommand{\doi}[1]{doi: #1}\else
  \providecommand{\doi}{doi: \begingroup \urlstyle{rm}\Url}\fi

\bibitem[Ahuja et~al.(1993)Ahuja, Magnanti, and Orlin]{ahuja1993network}
Ravindra~K Ahuja, Thomas~L Magnanti, and James~B Orlin.
\newblock \emph{Network flows: theory, algorithms, and applications}.
\newblock Prentice Hall, 1993.

\bibitem[Altschuler et~al.(2017)Altschuler, Weed, and
  Rigollet]{altschuler2017near}
Jason Altschuler, Jonathan Weed, and Philippe Rigollet.
\newblock Near-linear time approximation algorithms for optimal transport via
  {S}inkhorn iteration.
\newblock In \emph{Advances in Neural Information Processing Systems},
  volume~30, 2017.

\bibitem[Arjovsky et~al.(2017)Arjovsky, Chintala, and
  Bottou]{arjovsky2017wasserstein}
Martin Arjovsky, Soumith Chintala, and L{\'e}on Bottou.
\newblock {W}asserstein generative adversarial networks.
\newblock In \emph{International Conference on Machine Learning}, pages
  214--223, 2017.

\bibitem[Beck and Tetruashvili(2013)]{beck2013convergence}
Amir Beck and Luba Tetruashvili.
\newblock On the convergence of block coordinate descent type methods.
\newblock \emph{SIAM Journal on Optimization}, 23\penalty0 (4):\penalty0
  2037--2060, 2013.

\bibitem[Blondel et~al.(2018)Blondel, Seguy, and Rolet]{blondel2018smooth}
Mathieu Blondel, Vivien Seguy, and Antoine Rolet.
\newblock Smooth and sparse optimal transport.
\newblock In \emph{International Conference on Artificial Intelligence and
  Statistics (AISTATS)}, pages 880--889, 2018.

\bibitem[Bonneel and Coeurjolly(2019)]{bonneel2019spot}
Nicolas Bonneel and David Coeurjolly.
\newblock {SPOT}: Sliced partial optimal transport.
\newblock \emph{ACM Trans. Graph.}, 38\penalty0 (4), July 2019.
\newblock ISSN 0730-0301.
\newblock \doi{10.1145/3306346.3323021}.
\newblock URL \url{https://doi.org/10.1145/3306346.3323021}.

\bibitem[Bregman(1967)]{bregman1967relaxation}
Lev~M Bregman.
\newblock The relaxation method of finding the common point of convex sets and
  its application to the solution of problems in convex programming.
\newblock \emph{USSR Computational Mathematics and Mathematical Physics},
  7\penalty0 (3):\penalty0 200--217, 1967.

\bibitem[Caffarelli and McCann(2010)]{caffarelli2010free}
Luis Caffarelli and Robert~J. McCann.
\newblock Free boundaries in optimal transport and {M}onge--{A}mp{\`e}re
  obstacle problems.
\newblock \emph{Annals of Mathematics}, 171\penalty0 (2):\penalty0 673--730,
  2010.
\newblock ISSN 0003-486X.
\newblock \doi{10.4007/annals.2010.171.673}.
\newblock URL \url{https://doi.org/10.4007/annals.2010.171.673}.

\bibitem[Chapel et~al.(2020)Chapel, Alaya, and Gasso]{chapel2020partial}
Laetitia Chapel, Mokhtar~Z. Alaya, and Gilles Gasso.
\newblock Partial optimal transport with applications on positive-unlabeled
  learning.
\newblock In \emph{Advances in Neural Information Processing Systems},
  volume~33, pages 2903--2913, 2020.

\bibitem[Chizat et~al.(2018{\natexlab{a}})Chizat, Peyr{\'e}, Schmitzer, and
  Vialard]{chizat2018scaling}
L{\'e}na{\"\i}c Chizat, Gabriel Peyr{\'e}, Bernhard Schmitzer, and
  Fran{\c{c}}ois-Xavier Vialard.
\newblock Scaling algorithms for unbalanced optimal transport problems.
\newblock \emph{Mathematics of Computation}, 87\penalty0 (314):\penalty0
  2563--2609, 2018{\natexlab{a}}.

\bibitem[Chizat et~al.(2018{\natexlab{b}})Chizat, Peyr{\'e}, Schmitzer, and
  Vialard]{chizat2018unbalanced}
L{\'e}na{\"\i}c Chizat, Gabriel Peyr{\'e}, Bernhard Schmitzer, and
  Fran{\c{c}}ois-Xavier Vialard.
\newblock Unbalanced optimal transport: Dynamic and {K}antorovich formulations.
\newblock \emph{Journal of Functional Analysis}, 274\penalty0 (11):\penalty0
  3090--3123, 2018{\natexlab{b}}.

\bibitem[Courty et~al.(2017)Courty, Flamary, Tuia, and
  Rakotomamonjy]{courty2017optimal}
Nicolas Courty, R{\'e}mi Flamary, Devis Tuia, and Alain Rakotomamonjy.
\newblock Optimal transport for domain adaptation.
\newblock \emph{IEEE Transactions on Pattern Analysis and Machine
  Intelligence}, 39\penalty0 (9):\penalty0 1853--1865, 2017.

\bibitem[Csisz{\'a}r(1975)]{csiszar1975divergence}
Imre Csisz{\'a}r.
\newblock {I}-divergence geometry of probability distributions and minimization
  problems.
\newblock \emph{The Annals of Probability}, 3\penalty0 (1):\penalty0 146--158,
  1975.

\bibitem[Cuturi(2013)]{cuturi2013sinkhorn}
Marco Cuturi.
\newblock Sinkhorn distances: Lightspeed computation of optimal transport.
\newblock In \emph{Advances in Neural Information Processing Systems},
  volume~26, 2013.

\bibitem[Cuturi and Doucet(2014)]{cuturi2014fast}
Marco Cuturi and Arnaud Doucet.
\newblock Fast computation of {W}asserstein barycenters.
\newblock In \emph{International Conference on Machine Learning}, pages
  685--693, 2014.

\bibitem[Cuturi and Peyr{\'e}(2018)]{cuturi2018semidual}
Marco Cuturi and Gabriel Peyr{\'e}.
\newblock Semidual regularized optimal transport.
\newblock \emph{SIAM Review}, 60\penalty0 (4):\penalty0 941--965, 2018.

\bibitem[De~March and Henry-Labord{\`e}re(2019)]{demarch2019entropic}
Hadrien De~March and Pierre Henry-Labord{\`e}re.
\newblock Building arbitrage-free implied volatility: {S}inkhorn's algorithm
  and variants.
\newblock \emph{arXiv preprint arXiv:1902.04456}, 2019.

\bibitem[Dvurechensky et~al.(2018)Dvurechensky, Gasnikov, and
  Kroshnin]{dvurechensky2018computational}
Pavel Dvurechensky, Alexander Gasnikov, and Alexey Kroshnin.
\newblock Computational optimal transport: Complexity by accelerated gradient
  descent is better than by {S}inkhorn's algorithm.
\newblock In \emph{International Conference on Machine Learning}, pages
  1367--1376, 2018.

\bibitem[Eckstein and Kupper(2021)]{ecksteinkupper2021computation}
Stephan Eckstein and Michael Kupper.
\newblock Computation of optimal transport and related hedging problems via
  penalization and neural networks.
\newblock \emph{Applied Mathematics \& Optimization}, 83\penalty0 (2):\penalty0
  639--667, 2021.

\bibitem[Fedus et~al.(2022)Fedus, Zoph, and Shazeer]{fedus2022switch}
William Fedus, Barret Zoph, and Noam Shazeer.
\newblock Switch {T}ransformers: scaling to trillion parameter models with
  simple and efficient sparsity.
\newblock \emph{Journal of Machine Learning Research}, 23\penalty0
  (120):\penalty0 1--39, 2022.

\bibitem[Genevay et~al.(2018)Genevay, Peyr{\'e}, and
  Cuturi]{genevay2018learning}
Aude Genevay, Gabriel Peyr{\'e}, and Marco Cuturi.
\newblock Learning generative models with {S}inkhorn divergences.
\newblock In \emph{International Conference on Artificial Intelligence and
  Statistics}, pages 1608--1617, 2018.

\bibitem[Huangfu and Hall(2018)]{huangfu2018parallelizing}
Qi~Huangfu and J.~A.~Julian Hall.
\newblock Parallelizing the dual revised simplex method.
\newblock \emph{Mathematical Programming Computation}, 10\penalty0
  (1):\penalty0 119--142, 2018.

\bibitem[Kantorovich(1942)]{kantorovich1942translation}
L.~V. Kantorovich.
\newblock On the translocation of masses (in {R}ussian).
\newblock \emph{Dokl. Akad. Nauk SSSR}, 37:\penalty0 227--229, 1942.

\bibitem[Kov{\'a}{\v{c}}ov{\'a} et~al.(2025)Kov{\'a}{\v{c}}ov{\'a}, Menz, and
  Patel]{kovacova2025non}
Gabriela Kov{\'a}{\v{c}}ov{\'a}, Georg Menz, and Niket Patel.
\newblock Non-conservative optimal transport.
\newblock \emph{arXiv preprint arXiv:2510.03332}, 2025.

\bibitem[Kusner et~al.(2015)Kusner, Sun, Kolkin, and
  Weinberger]{kusner2015word}
Matt Kusner, Yu~Sun, Nicholas Kolkin, and Kilian Weinberger.
\newblock From word embeddings to document distances.
\newblock In \emph{International Conference on Machine Learning}, pages
  957--966, 2015.

\bibitem[Lepikhin et~al.(2021)Lepikhin, Lee, Xu, Chen, Firat, Huang, Krikun,
  Shazeer, and Chen]{lepikhin2021gshard}
Dmitry Lepikhin, HyoukJoong Lee, Yuanzhong Xu, Dehao Chen, Orhan Firat, Yanping
  Huang, Maxim Krikun, Noam Shazeer, and Zhifeng Chen.
\newblock {GS}hard: Scaling giant models with conditional computation and
  automatic sharding.
\newblock In \emph{International Conference on Learning Representations}, 2021.

\bibitem[Lewis et~al.(2021)Lewis, Bhosale, Dettmers, Goyal, and
  Zettlemoyer]{lewis2021base}
Mike Lewis, Shruti Bhosale, Tim Dettmers, Naman Goyal, and Luke Zettlemoyer.
\newblock {BASE} layers: Simplifying training of large, sparse models.
\newblock In \emph{International Conference on Machine Learning}, pages
  6265--6274, 2021.

\bibitem[Liero et~al.(2018)Liero, Mielke, and Savar{\'e}]{liero2018optimal}
Matthias Liero, Alexander Mielke, and Giuseppe Savar{\'e}.
\newblock Optimal entropy-transport problems and a new
  {H}ellinger--{K}antorovich distance between positive measures.
\newblock \emph{Inventiones Mathematicae}, 211\penalty0 (3):\penalty0
  969--1117, 2018.

\bibitem[Luo and Tseng(1992)]{luo1992convergence}
Zhi-Quan Luo and Paul Tseng.
\newblock On the convergence of the coordinate descent method for convex
  differentiable minimization.
\newblock \emph{Journal of Optimization Theory and Applications}, 72\penalty0
  (1):\penalty0 7--35, 1992.

\bibitem[Merity et~al.(2017)Merity, Xiong, Bradbury, and
  Socher]{merity2017pointer}
Stephen Merity, Caiming Xiong, James Bradbury, and Richard Socher.
\newblock Pointer sentinel mixture models.
\newblock In \emph{International Conference on Learning Representations
  (ICLR)}, 2017.

\bibitem[Monge(1781)]{monge1781memoire}
Gaspard Monge.
\newblock M{\'e}moire sur la th{\'e}orie des d{\'e}blais et des remblais.
\newblock \emph{Histoire de l'Acad{\'e}mie Royale des Sciences de Paris}, pages
  666--704, 1781.

\bibitem[Peyr{\'e} and Cuturi(2019)]{peyre2019computational}
Gabriel Peyr{\'e} and Marco Cuturi.
\newblock Computational optimal transport with applications to data sciences.
\newblock \emph{Foundations and Trends in Machine Learning}, 11\penalty0
  (5-6):\penalty0 355--607, 2019.

\bibitem[Schiebinger et~al.(2019)Schiebinger, Shu, Tabaka, Cleary, Subramanian,
  Solomon, Gould, Liu, Lin, Berber, et~al.]{schiebinger2019optimal}
Geoffrey Schiebinger, Jian Shu, Marcin Tabaka, Brian Cleary, Vidya Subramanian,
  Aryeh Solomon, Joshua Gould, Siyan Liu, Stacie Lin, Peter Berber, et~al.
\newblock Optimal-transport analysis of single-cell gene expression identifies
  developmental trajectories in reprogramming.
\newblock \emph{Cell}, 176\penalty0 (4):\penalty0 928--943, 2019.

\bibitem[S{\'e}journ{\'e} et~al.(2023)S{\'e}journ{\'e}, Peyr{\'e}, and
  Vialard]{TreZua23}
Thibault S{\'e}journ{\'e}, Gabriel Peyr{\'e}, and Fran{\c{c}}ois-Xavier
  Vialard.
\newblock Unbalanced optimal transport, from theory to numerics.
\newblock In \emph{Numerical Control: Part B}, volume~24 of \emph{Handbook of
  Numerical Analysis}, pages 407--471. Elsevier, 2023.

\bibitem[Shazeer et~al.(2017)Shazeer, Mirhoseini, Maziarz, Davis, Le, Hinton,
  and Dean]{shazeer2017outrageously}
Noam Shazeer, Azalia Mirhoseini, Krzysztof Maziarz, Andy Davis, Quoc Le,
  Geoffrey Hinton, and Jeff Dean.
\newblock Outrageously large neural networks: The sparsely-gated
  mixture-of-experts layer.
\newblock In \emph{International Conference on Learning Representations}, 2017.

\bibitem[Sinkhorn(1964)]{sinkhorn1964relationship}
Richard Sinkhorn.
\newblock A relationship between arbitrary positive matrices and doubly
  stochastic matrices.
\newblock \emph{The Annals of Mathematical Statistics}, 35\penalty0
  (2):\penalty0 876--879, 1964.

\bibitem[Villani(2009)]{villani2009optimal}
C{\'e}dric Villani.
\newblock \emph{Optimal transport: old and new}, volume 338 of
  \emph{Grundlehren der mathematischen Wissenschaften}.
\newblock Springer, 2009.
\newblock ISBN 9783540710509.
\newblock \doi{10.1007/978-3-540-71050-9}.
\newblock URL \url{https://doi.org/10.1007/978-3-540-71050-9}.

\bibitem[Zhou et~al.(2022)Zhou, Lei, Liu, Du, Huang, Zhao, Dai, Chen, Le, and
  Laudon]{zhou2022mixture}
Yanqi Zhou, Tao Lei, Hanxiao Liu, Nan Du, Yanping Huang, Vincent~Y. Zhao,
  Andrew Dai, Zhifeng Chen, Quoc Le, and James Laudon.
\newblock Mixture-of-experts with expert choice routing.
\newblock In \emph{Proceedings of the 36th International Conference on Neural
  Information Processing Systems}, NIPS '22, Red Hook, NY, USA, 2022. Curran
  Associates Inc.
\newblock ISBN 9781713871088.

\end{thebibliography}

\newpage
\appendix
\crefalias{section}{appendix}
\crefalias{subsection}{appendix}
\crefalias{subsubsection}{appendix}

\section*{Supplementary Material}

\noindent
This appendix follows the same two-application arc as the main text and adds one extension.
We first look \emph{under the hood of the solver} (\cref{sec:app-solver}): why the coupled Newton step is necessary, how fast the outer iteration converges as $\varepsilon$ varies, and how numerically exact the inner column solve is.
We then develop the two applications end to end. \Cref{sec:app-portfolio-depth} treats \emph{portfolio rebalancing}: how the friction-aware instance is generated, how the solver scales against LP, and, finally, the quality question a practitioner ultimately cares about, namely how close its plan lands to the exact unregularized LP.
\Cref{sec:app-moe-depth} treats \emph{Mixture-of-Experts routing}: the language-modeling protocol and tuning budgets, the controlled synthetic study that isolates \emph{why} quality-weighted balance helps, and the learning dynamics it induces.
\Cref{sec:app-multistage} then extends NC-OT to the \emph{multi-stage} setting, and \cref{sec:app-proofs} collects the proofs and derivations.
Each application subsection is self-contained: the problem setup, what the preservation map $m$ means in that domain, and how to read each result appear together, so the two studies can be read independently.

\section{Under the Hood of the Solver}\label{sec:app-solver}

Before the applications, we examine three empirical diagnostics: failure of the independent-column baseline on the tested instance, geometric outer residual decay, and warm-started inner accuracy on the reported configurations. These measurements do not show that Newton is the only valid algorithm or establish the assumptions of a convergence theorem for every reported configuration.

\subsection{Why the coupled Newton step is necessary}\label{sec:app-necessity}

See \cref{fig:convergence,tab:validation} in the main text for the convergence diagnostic and the comparison with the interior-point optimum.

The independent column update solves $N$ independent equations $C_j = \nu_j S$ using $S$ computed \emph{before} the update.
This ignores two couplings: (i)~each column's update changes $S$, invalidating the other columns' targets, and (ii)~the dual consistency constraint $\sum_j \nu_j \ell_j = 0$ is never enforced.
The independent solver converges confidently to a wrong preserved mass ($\Delta S / S^* \approx 6\%$) while the dual consistency violation stabilizes at a large nonzero value ($\approx 6$).
The coupled Newton resolves both issues simultaneously via the Sherman--Morrison step~\eqref{eq:SM-step} derived in \cref{sec:app-sm-derivation}.

\subsection{How fast the outer iteration converges}\label{sec:app-convergence-rate}

\begin{figure}[ht]
    \centering
    \includegraphics[width=\linewidth]{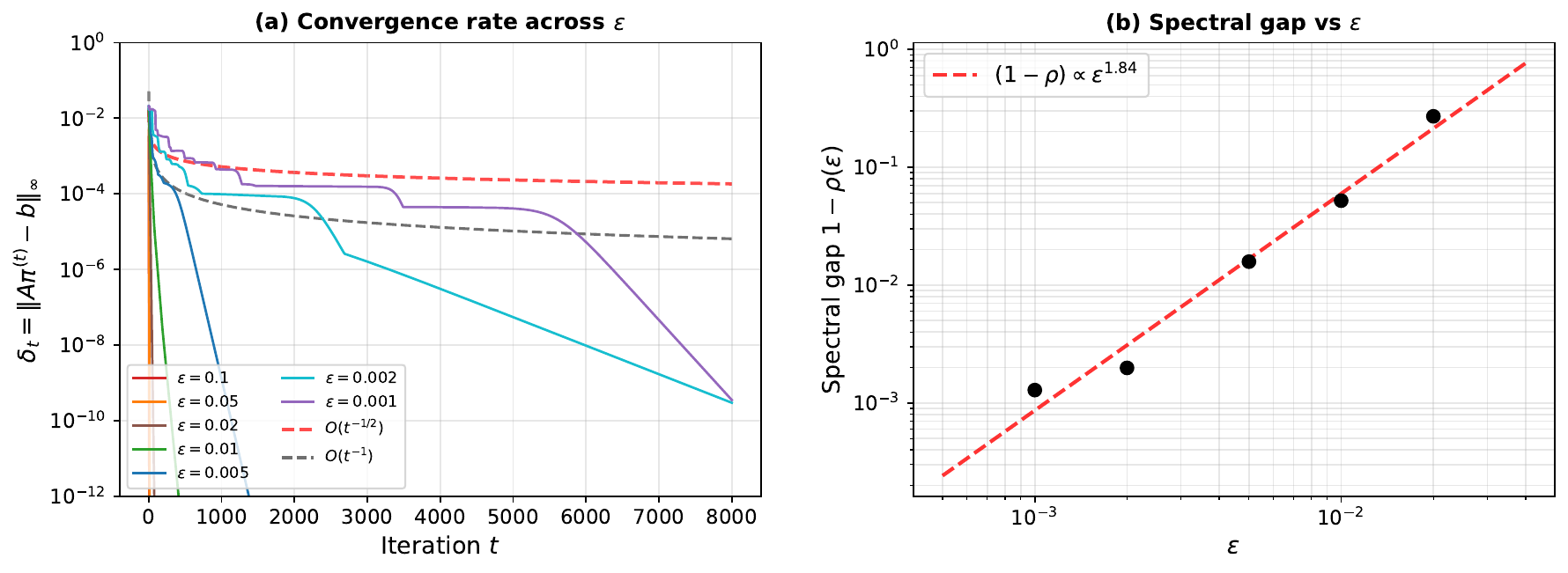}
    \caption{Convergence rate analysis ($N{=}100$, portfolio problem).
    \textbf{(a)}~$\delta_t$ vs.\ iteration for $\varepsilon \in \{0.001,\dots,0.1\}$; all exhibit strict linear convergence beating both $O(t^{-1/2})$ and $O(t^{-1})$ rates.
    The slower convergence at small $\varepsilon$ (e.g.\ $0.001$, $0.002$) is expected: the Gibbs kernel $K_{ij} = e^{-c_{ij}/\varepsilon}$ develops entries spanning $\sim e^{-\|c\|_\infty/\varepsilon}$ orders of magnitude, making the fixed-point map increasingly ill-conditioned. %
    \textbf{(b)}~Spectral gap $(1{-}\rho)$ vs.\ $\varepsilon$: the fitted exponent $(1{-}\rho) \propto \varepsilon^{1.84}$ quantifies how the convergence rate degrades as $\varepsilon \to 0$.}
    \label{fig:convergence-rate-appendix}
\end{figure}

Having established that the coupling is necessary, we ask how quickly the correct iteration converges, and how that depends on the regularization~$\varepsilon$.
\Cref{fig:convergence-rate-appendix} extends the convergence analysis from the main text to multiple regularization levels.
We define the empirical contraction ratio $\rho(\varepsilon)$ as the per-iteration multiplicative decay of the feasibility residual: $\delta_t \approx C\,\rho^t$, estimated via least-squares on $\log \delta_t$ vs.\ $t$.
Panel~(a) shows that the empirical rate is strictly linear (exponential decay of $\delta_t$) for all tested $\varepsilon$, far outpacing both the $O(t^{-1/2})$ worst-case bound of \cref{thm:rate-main} and even $O(t^{-1})$.
Panel~(b) reveals that the spectral gap $(1{-}\rho)$ scales as $(1-\rho) \propto \varepsilon^{1.84}$: smaller $\varepsilon$ tightens the contraction but convergence remains linear for all values tested.

\subsection{How exact the inner column solve is}\label{sec:app-newton-exact}

The outer convergence above assumes each column update is an exact projection onto $\mathcal{C}$. This is what the inner Newton loop delivers.
Each column solve is a rank-one--coupled root find for $\ell_j = \log v_j$ and converges quadratically. \Cref{tab:newton-residual} reports the worst-case inner residual $\mathrm{err}_F = \max_j |C_j - \nu_j S| / S$ after each Newton step over 20 seeds ($N{=}200$, $\varepsilon{=}0.1$).
On this diagnostic, the cold-start residual roughly squares each step, reaching $\sim\!10^{-17}$ by step~6; a single warm-started step already reaches $\sim\!10^{-17}$. This is an empirical accuracy observation, not an exact-projection guarantee for other instances. The finite-Newton result in \cref{thm:deployed-main} instead requires its stated first-step, exact-arithmetic, and safeguard conditions.

\begin{table}[ht]
\centering
\caption{Inner coupled-Newton convergence: worst-case column-balance residual $\mathrm{err}_F=\max_j|C_j-\nu_j S|/S$ after each Newton step over 20 seeds ($N{=}200$, $\varepsilon{=}0.1$). Cold start = first outer iteration; warm start = later outer iterations. Warm-start cells for steps ${\ge}3$ are blank because a single warm step already reaches machine precision; the cold curve is run to step~6 to display the full quadratic decay.}
\label{tab:newton-residual}
\vspace{2pt}
\renewcommand{\arraystretch}{1.15}
\scalebox{0.92}{
\begin{tabular}{r|ll}
\toprule
Newton step & cold start (first outer iter) & warm start (later outer iters) \\
\midrule
0 & $1.5\times10^{-2}$ & $3.5\times10^{-10}$ \\
1 & $8.6\times10^{-3}$ & $2.3\times10^{-17}$ \\
2 & $1.2\times10^{-3}$ & $1.4\times10^{-17}$ \\
3 & $3.4\times10^{-5}$ & n/a \\
4 & $1.6\times10^{-7}$ & n/a \\
5 & $1.5\times10^{-11}$ & n/a \\
6 & $1.8\times10^{-17}$ & n/a \\
\bottomrule
\end{tabular}}
\end{table}

\section{Portfolio Rebalancing in Depth}\label{sec:app-portfolio-depth}

This section develops the portfolio application end to end: how the friction-aware instance is generated (\cref{sec:app-portfolio-data}), how \algo scales against LP solvers and why the separable structure only helps the \emph{algorithm} and not the LP (\cref{sec:app-scaling-data,sec:app-separable-lp,sec:app-cflp}), and how close the resulting plan lands to the exact unregularized LP on the decision a portfolio manager actually acts on (\cref{sec:app-lp-gap}).

\subsection{How the friction-aware instance is generated}\label{sec:app-portfolio-data}

The tax instances (\cref{sec:app-common-accuracy}) and the multi-stage study (\cref{sec:app-multistage}) share the following data-generation process, which models a multi-asset rebalancing problem with bid--ask spreads, capital-gains taxes, and multiple tax lots.

Source and target portfolios are drawn as $\mu, \nu \sim \mathrm{Dirichlet}(5 \cdot \mathbf{1}_N)$, representing moderately concentrated holdings across $N$ assets (a concentration of $5$ yields realistic portfolio weights with no extreme sparsity).
The preservation map is \emph{separable}, $m_{ij} = m'_i \cdot m_j$ with
\[
    m'_i \sim \mathrm{Uniform}(0.92, 1.0), \qquad m_j \sim \mathrm{Uniform}(0.92, 1.0),
\]
where $m'_i$ and $m_j$ represent half-spreads at the bid (source) and ask (destination). The round-trip loss on any trade $(i \to j)$ is therefore $1 - m_{ij} \in [0.003, 0.154]$ (median $\approx 7\%$), capturing typical bid--ask friction for a diversified portfolio spanning liquid and moderately illiquid names.
Holding positions retain full value, $m_{ii} = 1$ (diagonal override). The override generally breaks the exact product form $m_{ij}=m'_im_j$, so these instances are solved on the full matrix.

The other experiments use separate generators without a diagonal override. In the scaling experiment (\cref{tab:scaling-full}, \cref{fig:convergence-rate}a), the separable runs use a pure product $m_{ij}=m'_im_j$ and the general runs a dense random matrix, both with $c=\max(1-m,0)$ and no tax. The separable-structure ablation (\cref{sec:app-separable-lp}), which gives the $607\times$ ratio, uses a pure product with independently sampled random costs.

The cost matrix introduces a \emph{capital-gains tax} as an additive source-only surcharge,
\[
    c_{ij} = \underbrace{(1 - m_{ij})}_{\text{spread loss}} + \underbrace{\tau_i}_{\text{tax cost}}, \qquad
    \tau_i = 0.20 \cdot \max(g_i, 0),
\]
where $g_i \sim \mathrm{Uniform}(-0.10, 0.30)$ is the embedded capital gain fraction for asset~$i$ (negative values represent loss lots).
The tax rate is $20\%$, applied only to unrealized gains ($g_i > 0$).
This creates the $c \ne 1 - m$ separation central to our paper: two edges with identical spread (the same $m$) can differ substantially in cost due to tax.
Diagonal entries have zero cost, $c_{ii} = 0$, since holding an asset pays no spread or tax.
A uniform sink cost $c_{\mathrm{sink}} = 0.05$ represents the option to leave mass unrouted (a cash position); in the portfolio interpretation, routing to the sink corresponds to raising cash rather than investing proceeds.

For the more detailed tax-lot analysis in \cref{sec:app-cost-vs-preservation}, each asset~$i$ holds $K_i = 5$ lots with sizes $n_{ik} \sim \mathrm{Uniform}(0,1)$ (normalized to the current position) and cost bases $B_{ik} = P_i \cdot (1 - g_{ik})$ where $g_{ik} \sim \mathrm{Uniform}(-0.15, 0.35)$.
The piecewise-linear tax function $L_i(u)$ selects lots in tax-efficient order (losses first), so the marginal tax rate increases as more of asset~$i$ is sold.
For the scaling benchmarks (\cref{sec:app-scaling-data}) we use the linearized $\tau_i$ approximation above, equivalent to a single lot per asset.
All experiments use a fixed random seed ($\text{seed}=42$) unless otherwise noted.

\subsection{How the solver scales against LP}\label{sec:app-scaling-data}

\cref{tab:scaling-full} gives the full wall-clock data underlying \cref{fig:convergence-rate}a.
Two scaling tables appear in this paper and answer \emph{different} questions under \emph{different} setups; we state their roles explicitly to avoid reading a cell of one as a cell of the other.
\cref{tab:scaling-full} (this subsection) is the \textbf{algorithm-scaling} comparison, \algo vs.\ a general-purpose LP solver (HiGHS) under $c=\max(1-m,0)$, and is the source of \cref{fig:convergence-rate}a and its fitted exponents.
\cref{tab:separable-lp} (next subsection) is a separate \textbf{LP-formulation ablation} (General LP vs.\ Separable LP vs.\ \algo) under a different setup (separable $m$, arbitrary $c \ne 1-m$); its $N{=}5{,}000$ General-LP cell ($1968$\,s) is \emph{not} the same experiment as the $N{=}5{,}000$ cell of \cref{tab:scaling-full} and should not be equated with it.

\begin{table}[ht]
\centering
\caption{\textbf{Algorithm scaling.} \algo vs.\ HiGHS LP wall-clock time under $c=\max(1-m,0)$ ($\eps = 0.01$, tol.~$10^{-9}$, median of 3 runs). The separable and general runs use pure-product and dense-random preservation maps, respectively, neither with the diagonal override of the tax instances.
LP cells at $N\le 1{,}000$ are measured directly; the $N{=}2{,}000$ and $N{=}5{,}000$ LP cells (previously extrapolated) are now \emph{measured} on the same machine. Both solvers hit our 3-hour wall-clock cap at $N{=}5{,}000$ without finishing, reported as $>\!3$\,hr. At $N{=}10{,}000$, only the NC-Sinkhorn values are extrapolated ($^\dagger$); LP values are not reported because the $N{=}5{,}000$ observations are right-censored by the cap.
Over the common measured range $N\in[100,1000]$, a single log-log least-squares fit gives \algo $\Theta(N^{2.0})$ for separable $m$ and $\Theta(N^{1.5})$ for general $m$, versus LP-simplex $\Theta(N^{3.2})$ and LP-IPM $\Theta(N^{2.6})$.}
\label{tab:scaling-full}
\vspace{2pt}
\renewcommand{\arraystretch}{1.15}
\scalebox{0.82}{
\begin{tabular}{r|rr|rr|rr}
\toprule
 & \multicolumn{2}{c|}{\algo (sep.~$m$)} & \multicolumn{2}{c|}{\algo (gen.~$m$)} & \multicolumn{2}{c}{HiGHS LP} \\
$N$ & Time & Iters & Time & Iters & Simplex & IPM \\
\midrule
5     & 0.3\,ms  & 3  & 2\,ms    & 26 & 1.2\,ms  & 1.2\,ms \\
10    & 0.4\,ms  & 3  & 3\,ms    & 51 & 1.2\,ms  & 1.5\,ms \\
20    & 0.3\,ms  & 3  & 3\,ms    & 41 & 2.2\,ms  & 3.3\,ms \\
50    & 0.6\,ms  & 3  & 2\,ms    & 18 & 10\,ms   & 17\,ms  \\
100   & 1.3\,ms  & 3  & 6\,ms    & 13 & 46\,ms   & 85\,ms  \\
200   & 5.3\,ms  & 3  & 8\,ms    & 8  & 388\,ms  & 407\,ms \\
500   & 31\,ms   & 3  & 43\,ms   & 6  & 6.0\,s   & 4.6\,s  \\
1000  & 122\,ms  & 3  & 154\,ms  & 5  & 70\,s    & 35\,s   \\
2000  & 516\,ms  & 3  & 482\,ms  & 4  & 22\,min   & 4\,min \\
5000  & 3.5\,s   & 3  & 2.6\,s   & 3  & $>\!3$\,hr (capped)   & $>\!3$\,hr (capped) \\
10000 & 17.2\,s$^\dagger$  & 3$^\dagger$  & 13.0\,s$^\dagger$  & 3$^\dagger$  & n/r & n/r \\
\bottomrule
\end{tabular}}
\end{table}

The measured-vs-measured speedup within this setup is $454\times$ at $N{=}1{,}000$ (LP-simplex $70$\,s vs.\ \algo general $154$\,ms), and at $N{=}5{,}000$ both LP solvers exceed the 3-hour cap while \algo finishes in $2.6$--$3.5$\,s, a lower bound of ${>}3{,}000\times$ (${>}4{,}100\times$ against the general-$m$ solve quoted in \cref{fig:convergence-rate}a), both at fixed $\eps=0.01$; we quote speedups only between numbers measured in the same setup.

\paragraph{Common objective-accuracy targets.}\label{sec:app-common-accuracy}
We additionally compare an optimized row-reduced Newton-CG refinement with HiGHS on identical inputs at prescribed unregularized transport-cost gaps, including sink cost. The refinement eliminates source rows exactly and uses matrix-free Newton-CG directions with Armijo backtracking; it is distinct from the exact constrained column-Newton variant of \cref{thm:deployed-main}. The separable instances use the generator of \cref{tab:separable-lp} and have no diagonal override, while the tax instances use the full matrix with $m_{ii}=1$. A target is accepted only with convergence, nonnegative entries, maximum absolute source/arrived-column residual at most $10^{-9}$, and maximum componentwise relative residual at most $10^{-6}$. The relative cost gap is $(C(\pi)-C_{\mathrm{LP}})/|C_{\mathrm{LP}}|$.

\begin{table}[ht]
\centering
\caption{Common-accuracy CPU comparisons on identical inputs. NC times include all regularization-continuation levels; HiGHS times include LP construction and optimal solve. Separable rows: single run. Tax rows: median of three runs ($N{=}5{,}000$: one run). The final cost gap corresponds to the accepted $0.1\%$ target.}
\label{tab:common-accuracy}
\small
\begin{tabular}{lr rrrr}
\toprule
Instance & $N$ & HiGHS (s) & NC $1\%$ (s) & NC $0.1\%$ (s) & Final gap (\%) \\
\midrule
Separable & 1000 & 6.0751 & 1.3246 & 1.6411 & 0.09646 \\
Separable & 2000 & 52.4611 & 4.3134 & 4.9374 & 0.09046 \\
Tax & 1000 & 9.5092 & 0.9938 & 2.6270 & 0.04044 \\
Tax & 2000 & 65.0344 & 4.1831 & 9.4992 & 0.03030 \\
Tax & 5000 & 1974.4042 & 54.2235 & 159.1656 & 0.05298 \\
\bottomrule
\end{tabular}
\end{table}

Independent reconstruction verifies the final plans, costs, and feasibility. The final regularization parameters are $10^{-5}$ and $5\times10^{-6}$ for the separable instances with $N=1000$ and $2000$, respectively; the tax runs use $5\times10^{-4}$. The known LP reference identifies the first qualifying continuation level retrospectively, rather than providing an autonomous stopping certificate. HiGHS terminates at optimality and may oversolve the requested accuracy. These comparisons show an instance- and accuracy-dependent advantage for the refinement, not a universal scaling law. They are separate from the fixed-$\eps$ timing in \cref{tab:separable-lp}; its $607\times$ ratio is not a certified matched-accuracy speedup.

At $N{=}5{,}000$ the default $\eps$ schedule did not converge past $\eps=0.005$, so this row uses a finer schedule. On the same instance, an implementation specialized to its separable structure reaches a $3.79\%$ gap at $\eps=0.0035$ in a median of $2.28$\,s over three runs, versus $1{,}974.4$\,s for HiGHS: over $600\times$ faster in every run.

\subsection{Separable LP vs.\ General LP}\label{sec:app-separable-lp}

When $m_{ij} = m'_i m_j$, despite the algebraic simplification, the LP still operates over $N^2$ plan entries because the cost $c$ couples all of them.

\cref{tab:separable-lp} compares the three formulations on arbitrary $c$ (not $c = 1-m$) with separable~$m$.
The separable LP provides only marginal speedup ($1.0$--$1.6\times$) over the general LP because both must operate over $N^2$ plan entries coupled through the cost matrix~$c$.
By contrast, \algo exploits the separable structure \emph{algorithmically}, achieving a $607\times$ speedup over the General LP at $N{=}5{,}000$ \emph{within this ablation's setup} ($1968$\,s vs.\ $3.2$\,s); it is a different experiment from \cref{tab:scaling-full}. It is a fixed-$\eps$ timing: on the same input, the optimal LP cost is $2.70\times10^{-5}$ and the plan at $\eps=0.01$ costs $9.98\times10^{-3}$. \Cref{sec:app-common-accuracy} gives comparisons at matched accuracy.

\begin{table}[ht]
\centering
\caption{\textbf{LP-formulation ablation} (separate experiment from \cref{tab:scaling-full}). General LP vs.\ Separable LP vs.\ \algo (arbitrary $c \ne 1-m$, separable $m$, HiGHS simplex, median of 3 runs for $N \le 1{,}000$, single run for $N > 1{,}000$).
Although the separable factorization $m_{ij} = m'_i m_j$ simplifies the constraint structure, LP solvers cannot exploit it effectively: the Separable LP is only $1.0$--$1.6\times$ faster than the General LP because both must operate over $N^2$ plan entries coupled through the cost matrix~$c$. Small-$N$ NC-Sinkhorn timings are mildly non-monotonic because fixed overhead and timing noise are comparable to the millisecond solve time.
By contrast, \algo exploits the separable structure \emph{algorithmically} via the Gibbs kernel, achieving $607\times$ speedup over the General LP at $N{=}5{,}000$; the $1968$\,s General-LP cell here is not the same experiment as the $N{=}5{,}000$ cell of \cref{tab:scaling-full}.}
\label{tab:separable-lp}
\vspace{2pt}
\renewcommand{\arraystretch}{1.15}
\scalebox{0.82}{
\begin{tabular}{r|rrr|rr}
\toprule
$N$ & General LP & Separable LP & \algo & Gen/NC-S & Gen/Sep \\
\midrule
50    & 14\,ms   & 9\,ms    & 4\,ms    & 3.4$\times$   & 1.6$\times$ \\
100   & 36\,ms   & 35\,ms   & 14\,ms   & 2.6$\times$   & 1.0$\times$ \\
200   & 174\,ms  & 152\,ms  & 10\,ms   & 18$\times$    & 1.1$\times$ \\
500   & 1.2\,s   & 1.1\,s   & 55\,ms   & 22$\times$    & 1.1$\times$ \\
1000  & 6.5\,s   & 6.1\,s   & 176\,ms  & 37$\times$    & 1.1$\times$ \\
2000  & 52\,s    & 39\,s    & 0.68\,s  & 77$\times$    & 1.3$\times$ \\
5000  & 1968\,s  & 1612\,s  & 3.2\,s   & 607$\times$   & 1.2$\times$ \\
\bottomrule
\end{tabular}}
\end{table}

\subsection{Closed-Form LP When \texorpdfstring{$c = 1 - m$}{c = 1 - m}}\label{sec:app-cflp}

When $m_{ij} = m'_im_j$ and $c_{ij} = 1 - m_{ij}$, the LP objective simplifies dramatically:
\[
    \textstyle\sum_{ij} (1 - m'_im_j)\,\pi_{ij} = \sum_i \mu_i - S.
\]
The cost depends only on the total preserved mass $S$, not on individual plan entries.
The $NM$ variables collapse to an $O(N+M)$ threshold problem:
given a target $S$, each column $j$ independently saturates its capacity $\nu_j S$ using the cheapest source rows (sorted by $c_{\cdot j}$), and bisection on $S$ satisfies the budget.

This closed-form LP (CF-LP) is applicable when the only friction is proportional loss, e.g., bid-ask spreads with $c_{ij} = 1 - m_{ij}$.
In such settings CF-LP achieves $10$--$4{,}500\times$ speedup over generic LP at $N = 500$.
However, most applications involve an independent cost matrix $c$ (e.g., Euclidean distance), so CF-LP is restricted to a narrow special case.
We therefore present it here for completeness rather than as a primary contribution.

\subsection{Closeness to the Exact Unregularized LP}\label{sec:app-lp-gap}

We quantify how close the entropic \algo plan is to the exact \emph{unregularized} NC-OT optimum on the portfolio problem (separable bid--ask $m$, capital-gains tax cost $c \ne 1-m$; the regime where NC-OT is genuinely needed). Let $\pi^\star$ be the exact LP optimum (scipy/HiGHS, no entropic regularization) and $\pi_\varepsilon$ the \algo plan. We report two quantities:
\begin{itemize}[nosep,leftmargin=1.4em]
  \item the \textbf{objective gap} $\Delta_{\mathrm{obj}} = \langle c, \pi_\varepsilon\rangle - \langle c, \pi^\star\rangle$ (how much more expensive the regularized plan is);
  \item the \textbf{tracking error} $\mathrm{TE} = \max_j |\hat\nu_j - \nu_j|$ with $\hat\nu_j = \tfrac{1}{S}\sum_i m_{ij}(\pi_\varepsilon)_{ij}$, i.e.\ the worst-case deviation of the realized arrived allocation from the target shape (the decision a portfolio manager acts on).
\end{itemize}

\begin{table}[ht]
\centering
\caption{Distance of \algo to the exact \emph{unregularized} LP optimum on the portfolio problem ($c\ne 1-m$, Dirichlet marginals, seed 42). The tracking error (arrived-allocation decision) is at machine precision for \emph{all} $N$ and \emph{all} $\varepsilon$, because the target-shape constraint is enforced exactly; it is $\varepsilon$-independent. The objective gap to the unregularized LP shrinks by roughly an order of magnitude per $\varepsilon$ halving, to relative ${<}1\%$ at $\varepsilon{=}0.002$.}
\label{tab:lp-gap}
\vspace{2pt}
\renewcommand{\arraystretch}{1.2}
\scalebox{0.9}{
\begin{tabular}{r|r|rrr|r}
\toprule
 & & \multicolumn{3}{c|}{$\Delta_{\mathrm{obj}} = \langle c,\pi_\varepsilon\rangle - \langle c,\pi^\star\rangle$} & \\
$N$ & $\langle c,\pi^\star\rangle$ & $\varepsilon{=}0.01$ & $\varepsilon{=}0.005$ & $\varepsilon{=}0.002$ & $\max\mathrm{TE}$ \\
\midrule
100  & $1.7\times10^{-2}$ & $3.9\times10^{-3}$ & $4.9\times10^{-4}$ & $3.5\times10^{-5}$ & $1\times10^{-15}$ \\
500  & $2.0\times10^{-2}$ & $7.2\times10^{-3}$ & $8.2\times10^{-4}$ & $1.0\times10^{-4}$ & $1\times10^{-15}$ \\
1000 & $2.0\times10^{-2}$ & $9.8\times10^{-3}$ & $1.2\times10^{-3}$ & $1.4\times10^{-4}$ & $1\times10^{-14}$ \\
\bottomrule
\end{tabular}}
\end{table}

Two points follow. First, the two error notions are \emph{decoupled}: the arrived-allocation decision is exact regardless of $\varepsilon$ (hard constraint), while the objective gap is controlled separately by $\varepsilon$. Second, the objective values $\langle c,\pi^\star\rangle$ are nearly constant in $N$ because the problem is intensive (marginals normalize to $1$ and per-edge costs are $N$-independent). Taken with the scaling data (\cref{tab:scaling-full}), this delineates the operating regime: at small $N$ the exact LP is affordable and \algo matches it closely; at large $N$ the LP is intractable while \algo retains an exact arrived allocation and an objective within ${<}1\%$ of optimal at small $\varepsilon$.

\section{Mixture-of-Experts Routing in Depth}\label{sec:app-moe-depth}

We now turn from the portfolio study to the learned-routing application. The thread here is \emph{why} quality-weighted balance helps: we first certify with an exact LP that the quality gap between NC-OT and greedy routers is a \emph{necessary} consequence of the balance constraint rather than solver slack (\cref{sec:app-lp-feasibility}); we then isolate the mechanism on a controlled synthetic routing problem (\cref{sec:app-moe-synthetic}); give the full language-modeling protocol, baselines, and tuning budgets (\cref{sec:app-lm-details}); and finally trace how the routing shapes expert specialization over training (\cref{sec:app-dynamics}).

\subsection{An exact-LP feasibility certificate}\label{sec:app-lp-feasibility}

\begin{figure}[t]
\centering
\includegraphics[width=0.7\textwidth]{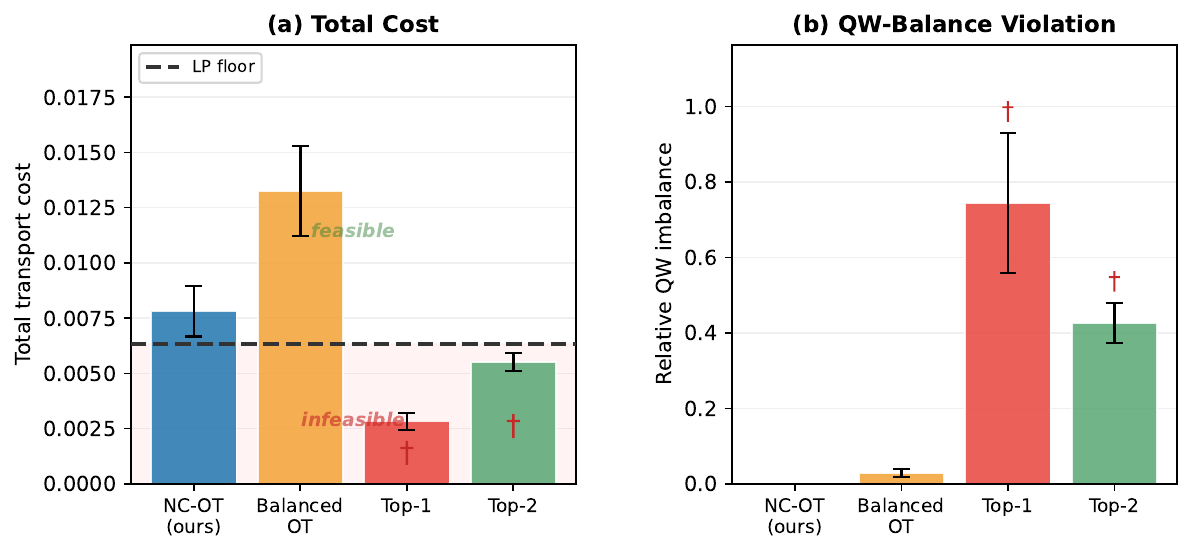}
\caption{LP feasibility certificate (5 seeds, mean $\pm$ std).
\textbf{(a)}~Total cost: the dashed line is the LP floor (minimum over all QW-balanced plans). NC-OT and Balanced OT lie above the floor (feasible); Top-$k$ ($\dagger$) falls below, proving their plans violate QW-balance.
\textbf{(b)}~Relative QW imbalance $\max_j |\hat{\nu}_j - \nu_j|/\nu_j$: NC-OT achieves zero violation; Top-$k$ exceeds $50\%$.
Per-expert breakdowns, routing heatmaps, and throughput curves are in \cref{fig:moe-downstream,fig:moe-heatmaps}.}
\label{fig:lp-feasibility}
\end{figure}

To verify that the quality gap between NC-OT and greedy methods is a necessary consequence of load balance rather than algorithmic suboptimality, we solve the NC-OT LP \emph{without} entropic regularization (CVXPY/Clarabel, exact optimum) over 5 seeds.
The LP cost provides a hard floor: no QW-feasible plan can achieve less.
See \cref{fig:lp-feasibility} in the main text for the results.

\subsection{A controlled synthetic routing study}\label{sec:app-moe-synthetic}

The language modeling experiment in \cref{sec:moe} uses NC-OT as a gradient-detached routing step with a dynamically learned preservation map.
To isolate the routing mechanism in a controlled setting, we additionally study a synthetic problem with known structure.

\textbf{Setup.}
We route 128 token types to 16 experts arranged in 4 specialization blocks.
Within-block quality is high ($m\!\approx\!0.95$--$1.0$) while cross-block quality drops to $m\!\approx\!0.70$.
We compare \algo (Algorithm~\ref{algo:nc-sinkhorn}) against six baselines: unconstrained top-$k$ ($k{=}1,2$); capacity-constrained top-1 with capacity factor $F{=}1.0$ and $F{=}1.25$ (Switch Transformer~\citep{fedus2022switch}); expert-choice routing~\citep{zhou2022mixture}; and balanced Sinkhorn~\citep{lewis2021base}.
All numbers are averaged over 20 seeds.
We report \emph{worst-expert accuracy} $\min_j \hat{a}_j$, where $\hat{a}_j = \sum_i m_{ij}^{\beta}\pi_{ij}/\sum_i \pi_{ij}$ ($\beta{=}3$), and \emph{relative QW-imbalance} $\max_j |\hat{\nu}_j - \nu_j|/\nu_j$.

\begin{figure}[ht]
\centering
\includegraphics[width=\textwidth]{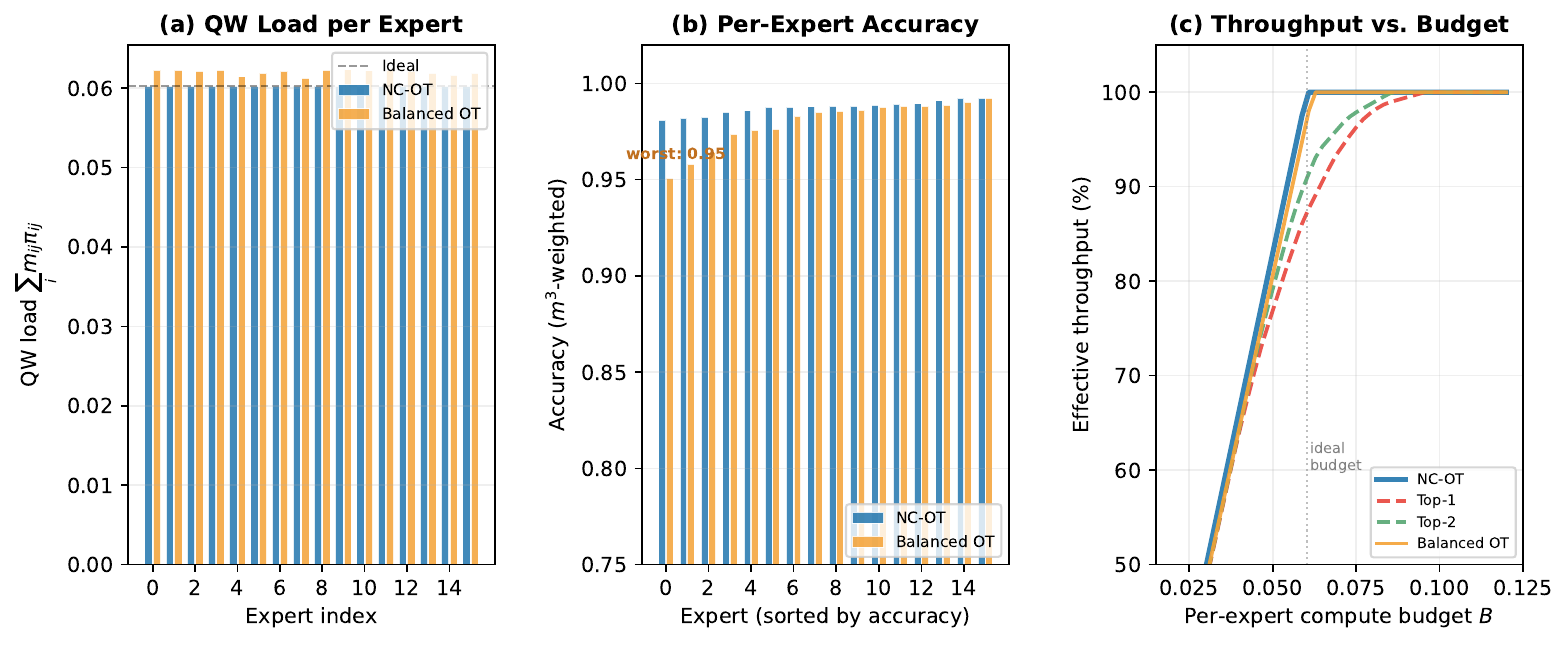}
\caption{MoE routing quality (128 token types, 16 experts; means $\pm$ std over 20 seeds).
\textbf{(a)}~Per-expert QW load: NC-OT (blue) is perfectly flat; Balanced OT (orange) shows visible variation.
\textbf{(b)}~Per-expert accuracy ($m^3$-weighted, sorted): NC-OT worst expert $0.983$ vs.\ Balanced OT worst $0.896$.
\textbf{(c)}~Effective throughput vs.\ per-expert budget: NC-OT reaches 100\% at the ideal budget; others require over-provisioning.}
\label{fig:moe-downstream}
\end{figure}

\textbf{Results.}
NC-OT is the \emph{only} method achieving exactly zero imbalance with the highest worst-expert accuracy ($0.983$); the full seven-method comparison is in \cref{tab:moe-routing-appendix}.
Top-1 reaches $0.978$ but at $91\%$ imbalance; Balanced OT has $3.4\%$ imbalance but degrades its worst expert to $0.896$ because it balances raw mass rather than quality-weighted load.
NC-OT achieves $100\%$ effective throughput at the ideal per-expert budget vs.\ $99.6\%$ for Balanced OT and $81.4\%$ for Top-1 (\cref{fig:moe-downstream}).

\begin{table}[ht]
\centering
\caption{MoE routing comparison (128 token types, 16 experts, averaged over 20 seeds).  NC-OT is the only method achieving exactly zero imbalance while routing all tokens.  Worst-expert accuracy $\min_j \hat{a}_j$ with $\hat{a}_j = \sum_i m_{ij}^\beta \pi_{ij} / \sum_i \pi_{ij}$ ($\beta{=}3$).}
\label{tab:moe-routing-appendix}
\vspace{2pt}
\renewcommand{\arraystretch}{1.15}
\scalebox{0.92}{
\begin{tabular}{@{}lcrl@{}}
\toprule
\textbf{Method} & \textbf{Imbalance} & \textbf{Worst-Acc} & \textbf{Notes} \\
\midrule
\algo (ours)       & $\mathbf{0.000}$ & $\mathbf{0.983}$ & hard balance, no drops \\
Top-1              & $0.912$ & $0.978$ & no balance \\
Switch ($C{=}1.0$) & $0.584$ & $0.978$ & drops 21\% of tokens \\
Switch ($C{=}1.25$)& $0.631$ & $0.978$ & drops 11\% of tokens \\
Top-2              & $0.430$ & $0.974$ & moderate imbalance \\
Expert Choice      & $0.084$ & $0.600$ & 77\% tokens orphaned \\
Balanced OT        & $0.034$ & $0.896$ & residual QW-imbalance \\
\bottomrule
\end{tabular}}
\vspace{-5pt}
\end{table}

\begin{figure}[ht]
\centering
\includegraphics[width=\textwidth]{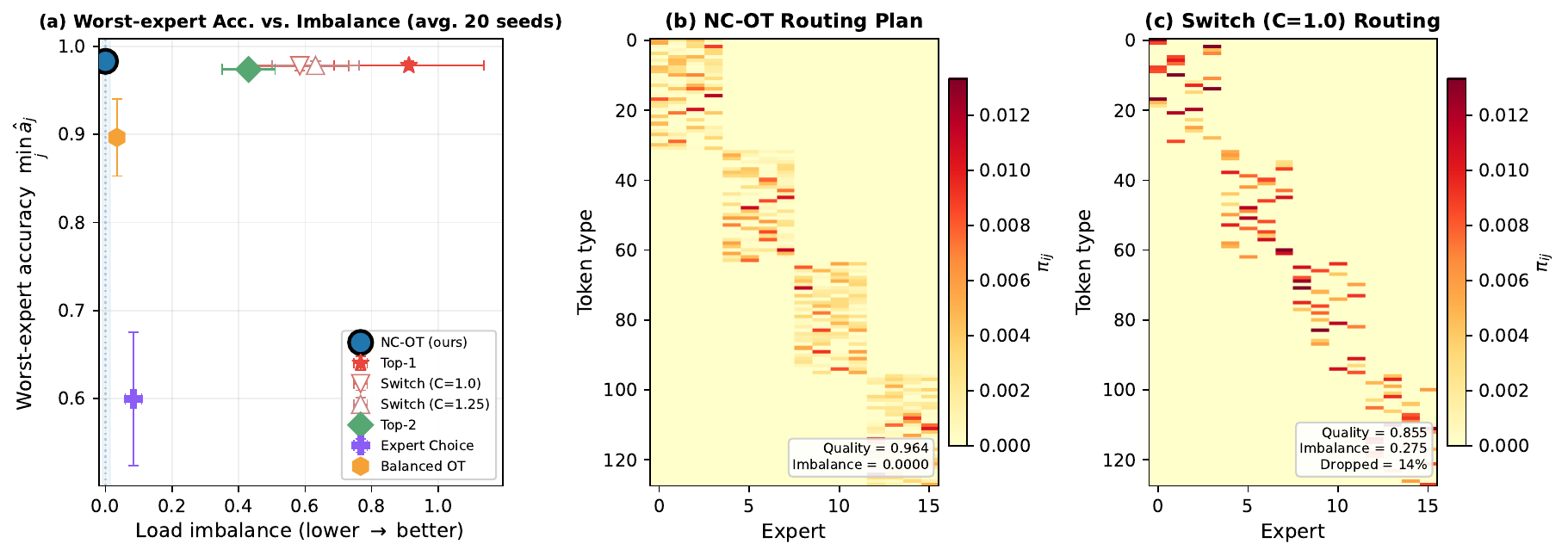}
\caption{MoE routing (128 token types, 16 experts; means $\pm$ std over 20 seeds). \textbf{(a)}~Worst-expert accuracy ($\min_j \hat{a}_j$) vs.\ load imbalance: NC-OT (blue circle, top-left corner) is the only method combining zero imbalance with high worst-expert accuracy; error bars show $\pm 1$ std.
\textbf{(b)}~NC-OT routing plan (representative seed): tokens are concentrated on specialist experts while quality-weighted load is distributed uniformly.
\textbf{(c)}~Switch Transformer ($C{=}1.0$) routing: drops 21\% of tokens yet still suffers 58\% imbalance.}
\label{fig:moe-heatmaps}
\end{figure}

\subsection{The language-modeling experiment: protocol, baselines, and tuning}\label{sec:app-lm-details}

This is the full protocol behind the WikiText-103 results in \cref{sec:moe} (\cref{tab:lm-results,tab:moe-crossover,tab:moe-tuned}): the architecture and training recipe, every routing baseline, and the single-knob tuning budget each method received.

\textbf{Architecture.}
4-layer Transformer with hidden dimension 256, 4 attention heads.
Layers 1 and 3 use a dense FFN of dimension 128; layers 2 and 4 use sparse MoE with top-2 gating and the same per-expert FFN dimension.
We vary the number of experts $E \in \{8, 32, 64, 128\}$ (and $E{=}256$ for the fixed-$\alpha$ control, \cref{tab:moe-crossover}). The token embedding and output head share weights. Exact parameter counts are 15.2M ($E{=}8$), 18.4M ($E{=}32$), 22.6M ($E{=}64$), 31.1M ($E{=}128$), and 48.0M for the $E{=}256$ control.
Tokenization uses the GPT-2 BPE vocabulary (50{,}257 tokens).

\textbf{Training.}
AdamW optimizer with learning rate $3{\times}10^{-4}$, weight decay $0.01$, cosine schedule with 1{,}000 linear warmup steps.
Batch size 32, sequence length 256, trained for 3{,}000 steps on WikiText-103~\citep{merity2017pointer} (119M train tokens).
All experiments run on NVIDIA A100-SXM4-40GB GPUs (CUDA); each configuration is repeated over 3 random seeds.

\textbf{NC-OT routing.}
The preservation map is $m(i,j) = \alpha + (1{-}\alpha)\,\sigma(\mathbf{x}_i^\top \mathbf{w}_j)$ where $\sigma$ is softmax over experts, giving $m \in [\alpha, 1]$.
The floor parameter is set as $\alpha = 1 - 2/E$, a simple heuristic that scales the non-conservative flexibility with the number of experts (e.g., $\alpha = 0.75$ at $E{=}8$; $\alpha \approx 0.98$ at $E{=}128$).
Transport cost is $c(i,j) = -\text{logit}(i,j) + \min_j \text{logit}(i,j)$ (shifted so $\min_j c(i,j) = 0$ per token).
The NC-Sinkhorn solver uses $\eps{=}0.1$, 10 outer iterations, and 5 coupled Newton steps per iteration.
The solver is detached (no gradients flow through it); gradients pass through the softmax weights at the chosen expert indices.

\textbf{Balanced OT routing.}
Standard entropic OT (Sinkhorn with $m{=}1$) using the same solver parameters ($\eps{=}0.1$, 10 iterations, 5 Newton steps).
This is the conservative ($m \equiv 1$) special case of NC-OT and serves as the primary ablation to isolate the effect of quality-weighted routing.
For the tuned comparison (\cref{tab:moe-tuned}) we additionally sweep its regularization $\varepsilon \in \{0.05, 0.10, 0.20\}$; the best value ($\varepsilon{=}0.05$, PPL $150.9$) is reported alongside the paper setting ($\varepsilon{=}0.1$, PPL $152.0$).

\textbf{GShard top-2 + auxiliary-loss routing.}
A GShard-style top-2 router~\citep{lepikhin2021gshard} with the standard load-balancing auxiliary loss $\mathcal{L}_{\text{aux}} = \lambda\, E \sum_j f_j p_j$, where $f_j$ is the fraction of tokens routed to expert $j$ and $p_j$ the mean gate probability. We report $\lambda \in \{0.01, 0.1\}$ (PPL $154.2$ / $158.3$ at $E{=}128$). This is the standard strong balanced-routing baseline; its balance is \emph{soft} (enforced by the added loss term) rather than the hard constraint of the OT methods.

\textbf{Top-2 routing.}
Standard top-2 gating with no load-balancing loss or capacity constraints.
This baseline highlights the cost of expert collapse when no balancing mechanism is employed.

\textbf{Expert utilization threshold.}
An expert is counted as ``alive'' if it receives more than a $0.1/E$ fraction of tokens on the validation set.
This adaptive threshold (rather than a fixed percentage) prevents false negatives at large $E$: with $E{=}128$ experts, a perfectly balanced router assigns ${\sim}0.78\%$ per expert, so a fixed $1\%$ threshold would incorrectly flag balanced experts as dead.

\textbf{Wall-clock overhead.}
NC-OT's routing overhead is dominated by the Sinkhorn solve (10 outer iterations $\times$ $O(B \cdot E)$ matrix-vector products per routing call).
At larger model scale, expert FFN computation ($O(B \cdot k \cdot d_{\text{ffn}})$) dominates the $O(B \cdot E)$ routing solve, amortizing the overhead.
In our setting ($d_{\text{ffn}}{=}128$, $E$ up to 128), routing adds ${\sim}$25--35\% wall-clock overhead over Top-2; this fraction would shrink with larger expert FFNs typical of production MoE models.

\textbf{Sensitivity to $\alpha$ and tuning protocol.}
At $E{=}128$, we swept $\alpha \in \{0.70, 0.80, 0.85, 0.90, 0.95, 0.97, 0.98, 0.99\}$ (8 values $\times$ 3 seeds).
High-$\alpha$ configurations ($\alpha \ge 0.80$) yield PPL in the narrow range $151.5$--$151.7$ with all 128 experts alive. In this plateau, the preservation map has little dynamic range, and the parameter-free default $\alpha{=}1{-}2/E \approx 0.984$ also lands there.
Lowering $\alpha$ to $0.7$ (with a warmup schedule, below) breaks out of this plateau and achieves PPL $148.5 \pm 0.2$.
We keep the two protocols strictly separate to avoid the tuned-vs-untuned confound: the \emph{default} row uses the parameter-free $\alpha{=}1{-}2/E$ heuristic (no warmup, PPL ${\sim}151.5$ at $E{=}128$), while the \emph{tuned} row uses $\alpha{=}0.7$ with a linear warmup ($0.95 \to 0.7$, preventing early expert collapse while gate logits are still random).
At the default setting NC-OT ($151.5$) and Balanced OT ($152.0$) are within noise; after tuning, NC-OT ($148.5$) is $2.4$ PPL below tuned Balanced OT ($150.9$) (\cref{tab:moe-tuned}), but over a larger search space, so this is not an equal-budget comparison. The earlier framing of a ``$3.5$-point improvement'' compared the \emph{tuned} NC-OT number against the \emph{default} Balanced OT number and is not like-for-like; we report the tuned-versus-tuned comparison instead. \Cref{tab:moe-tuning-budget} lists the search grid and selected value for every method.

\begin{table}[t]
\centering
\caption{Tuning budget for the $E{=}128$ MoE comparison (\cref{tab:moe-tuned}). Balanced OT searches one scalar and tuned NC-OT searches $\alpha$, adding a warmup at the lowest $\alpha$; the aux-loss baselines search the loss weight $\lambda$. All other hyperparameters (optimizer, schedule, steps, seeds) are shared.}
\label{tab:moe-tuning-budget}
\vspace{2pt}
\renewcommand{\arraystretch}{1.2}
\begin{tabular}{@{}lll@{}}
\toprule
\textbf{Method} & \textbf{Search grid} & \textbf{Selected} \\
\midrule
NC-OT (default) & n/a (parameter-free) & $\alpha{=}1{-}2/E$ \\
NC-OT (tuned)   & $\alpha \in \{0.80,\dots,0.99\}$; $\alpha{=}0.70$ with warmup & $\alpha{=}0.70$ + warmup \\
Balanced OT     & $\varepsilon \in \{0.05, 0.10, 0.20\}$ & $\varepsilon{=}0.05$ \\
GShard top-2    & $\lambda \in \{0.01, 0.10\}$ & $\lambda{=}0.01$ \\
Switch (top-1)  & $\lambda \in \{0.01, 0.10\}$, $F\in\{1.0,1.25\}$ & $\lambda{=}0.01$, $F{=}1.25$ \\
\bottomrule
\end{tabular}
\end{table}

\textbf{Executed Top-2 routing and alpha warmup.}
Exact quality-weighted balance is a property of the converged dense transport plan; the 10 solver iterations used in training leave a residual. In training, the plan selects each token's two experts, but the dispatch weights are the selected gate probabilities renormalized to sum to one, and Top-2 selection does not preserve the plan's balance. We therefore monitored the executed Top-2 weights and expert token counts on every training batch ($E{=}128$, $\alpha{=}0.95$ without alpha warmup, 3 seeds). Over the final 500 steps, NC-OT's token-count coefficient of variation (CV) across experts is $0.361$, and the CV of its quality-weighted executed load is $0.379$. In the same runs, with the architecture and training schedule of \cref{tab:moe-tuned}, NC-OT reaches validation PPL $151.43\pm1.15$ versus $152.17\pm0.87$ for Balanced OT ($\varepsilon{=}0.1$), so NC-OT is competitive without alpha warmup. These runs isolate warmup at one $\alpha$; they are not a full $\alpha\times$warmup factorial or an equal-budget tuning study.

\textbf{Fixed-$\alpha$ controls across expert count.}
Because the default heuristic ties $\alpha$ to $E$ through $\alpha{=}1{-}2/E$, it entangles the effect of the expert count with the effect of the floor. To disentangle them we rerun the comparison with a \emph{single} $\alpha{=}0.8$ held constant across all $E$ (same $\varepsilon{=}0.1$, 3 seeds), reported in \cref{tab:moe-crossover}. With $\alpha$ fixed, Balanced OT is slightly ahead at $E \le 64$ (a statistical match), and NC-OT's advantage then grows monotonically to $+0.5$ at $E{=}128$ and $+2.6$ PPL at $E{=}256$; since $\alpha$ is constant this is a property of the NC-OT mechanism rather than the $\alpha{=}1{-}2/E$ schedule. NC-OT's seed variance also shrinks with $E$ ($0.82 \to 0.11$), so the largest-$E$ gap is also the tightest.

\paragraph{Target distribution $\nu$.}\label{sec:app-nu-variants}
All experiments use the uniform target $\nu_j = 1/E$.
We also tested quality-weighted demand ($\nu_j \propto \sum_i m_{ij}\pi_{ij}$) and blends thereof at $E{=}8$; non-uniform variants had only a marginal effect on PPL (0.5--3 points), with the uniform prior remaining near-optimal.

\subsection{How the routing shapes expert specialization over training}\label{sec:app-dynamics}

The controlled study above is a single snapshot. A natural follow-up is whether the quality-starvation effect \emph{compounds} over training: if an expert consistently receives mismatched tokens, does its specialization degrade?

We simulate this with a simple model.
Each expert~$j$ maintains a specialization vector $w_j \in \Delta^{S-1}$ (probability over $S{=}4$ specializations), initialized uniformly.
At each training step: (i)~the affinity matrix is modulated by expert specialization, $m_{ij} \propto m_{\mathrm{base},ij} \cdot (S \cdot w_j[\mathrm{spec}(i)])^{0.5}$; (ii)~tokens are routed by the chosen method; (iii)~expert weights are updated via a quality-weighted gradient toward the specializations of received tokens.

\begin{figure}[ht]
\centering
\includegraphics[width=\textwidth]{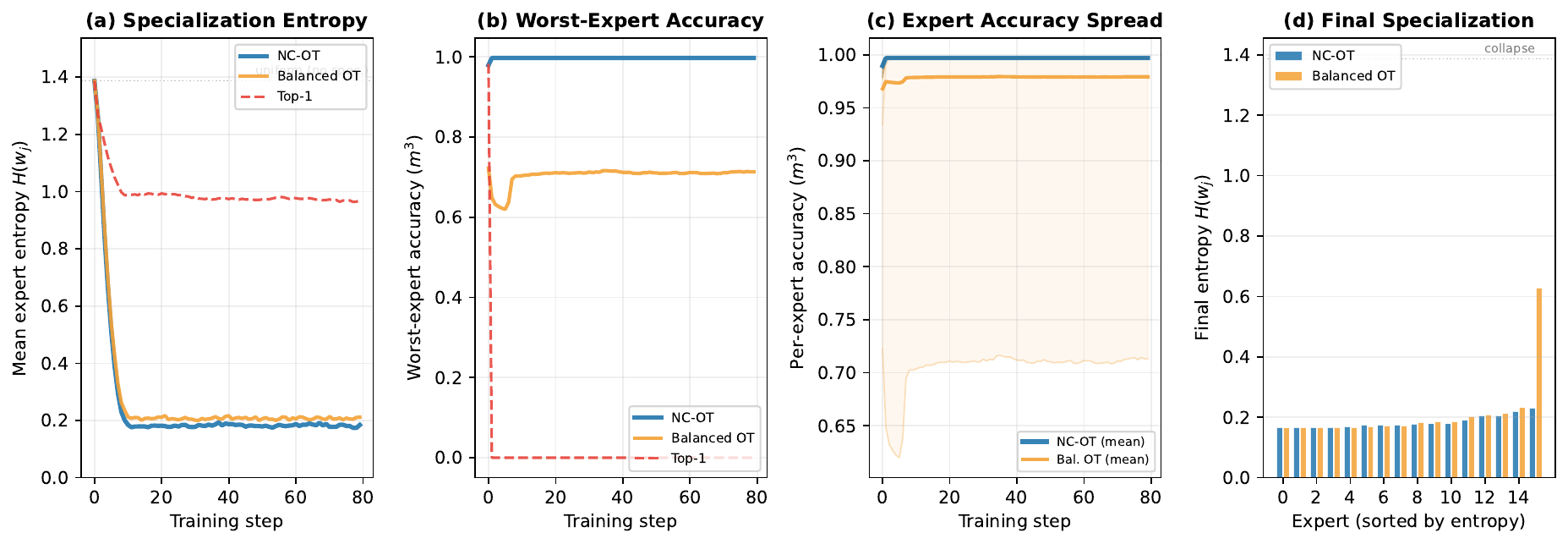}
\caption{Expert learning dynamics over 80 training steps.
\textbf{(a)}~Mean specialization entropy: NC-OT (blue) drops rapidly to $0.18$; Top-1 (red) barely decreases due to collapsed experts.
\textbf{(b)}~Worst-expert accuracy: NC-OT maintains $0.997$ uniformly; Balanced OT's worst expert stalls at~$0.71$; Top-1 drops to~$0$.
\textbf{(c)}~Per-expert accuracy trajectories (thin lines) and means (thick): NC-OT has tight spread; Balanced OT shows persistent outliers.
\textbf{(d)}~Final per-expert entropy: NC-OT uniformly low; Balanced OT has a clear worst-expert tail.}
\label{fig:dynamics}
\end{figure}

\textbf{Results (\cref{fig:dynamics}).}
Under NC-OT, all 16 experts converge to sharp specializations (mean entropy $0.18$, worst $0.23$) and uniform accuracy (worst expert $0.997$).
Balanced OT concentrates most experts well, but its worst expert retains entropy $0.63$ (nearly $3\times$ higher than NC-OT's worst) and accuracy $0.713$, because that expert consistently receives low-quality tokens (equal raw mass but mismatched specializations), receiving noisy gradients that prevent full specialization.
Top-1 routing causes catastrophic expert collapse: 12 out of 16 experts become dead (zero routed mass), the remaining 4 monopolize all tokens, mean entropy remains near the uniform ceiling ($0.97$), and worst-expert accuracy is $0.000$.

These dynamics illustrate the mechanism behind expert collapse in practice: load imbalance $\to$ poor training signal $\to$ further degradation.
NC-OT's hard quality-weighted balance ensures that \emph{every} expert receives a strong, well-matched gradient at every step, preventing this positive feedback loop.

\section{Multi-Stage NC-OT}\label{sec:app-multistage}

\begin{figure}[ht]
\centering
\includegraphics[width=\textwidth]{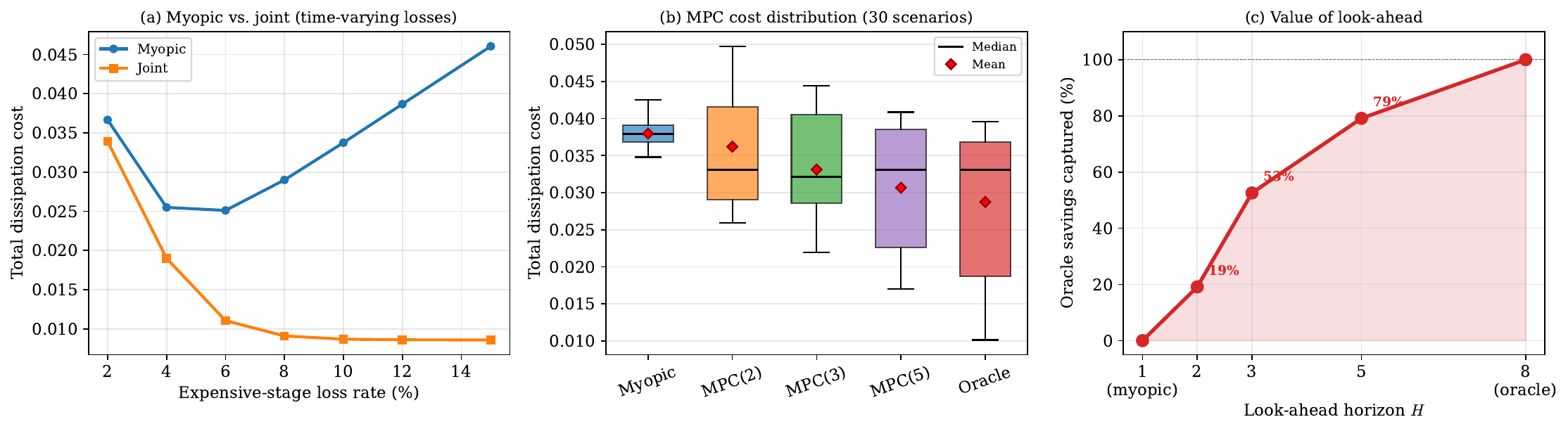}
\caption{Multi-stage NC-OT.
\textbf{(a)}~Myopic vs.\ joint cost under time-varying loss rates ($K{=}4$, $N{=}5$); joint optimization avoids high-loss stages, achieving up to $81\%$ cost reduction.
\textbf{(b)}~MPC cost distributions over 30 Monte Carlo scenarios ($K{=}8$, stochastic Markov losses).
\textbf{(c)}~Fraction of oracle savings captured as a function of MPC look-ahead horizon~$H$; MPC($5$) recovers $79\%$ of the savings.}
\label{fig:mpc}
\end{figure}

Real-world lossy transport often occurs over multiple stages: sequential rebalancing periods with time-varying preservation maps, shipments through multi-hop logistics chains, or staged chemical processes.
We discretize a continuous dynamic formulation into $K$ stages, evolving intermediate distributions $\mu_0 \to \mu_1 \to \cdots \to \mu_K = \tilde\nu$.
The joint optimization over intermediate targets is reminiscent of Wasserstein barycenter problems~\citep{cuturi2014fast}, but here each stage has a different lossy kernel.

\textbf{Myopic vs.\ joint optimization.}
The myopic approach solves each stage independently, passing the output distribution forward.
The joint approach treats intermediate targets $\mu_1, \dots, \mu_{K-1}$ as decision variables and minimizes total cost over the simplex via SLSQP with multi-start initialization:
\begin{equation}\label{eq:multistage}
    \min_{\mu_1, \dots, \mu_{K-1}} \sum_{k=0}^{K-1} \mathcal{C}^{(k)}(\mu_k, \mu_{k+1})
    \quad \text{s.t.}\quad \mu_0~\text{fixed},\; \mu_K = \tilde\nu.
\end{equation}

\textbf{Deterministic experiments.}
We first consider two deterministic settings where all future loss rates are known.

\emph{Experiment~1: Time-varying loss rates} (\cref{fig:mpc}a).
$K{=}4$ stages, $N{=}5$, with loss pattern [low, high, high, low] where low $= 0.3\%$ and the high rate varies from $2\%$ to $15\%$.
The joint optimizer re-routes mass through cheap stages, achieving $7.5\%$ cost reduction at $2\%$ high loss, growing to $81\%$ at $15\%$.
Intuitively, the optimizer front-loads trades in the initial cheap stage and back-loads in the final cheap stage, nearly skipping the expensive middle stages entirely.

\emph{Experiment~2: Location-specific loss windows.}
$K{=}4$, $N{=}4$.  Locations $\{0,1\}$ have low loss in stages 0--1 but high in 2--3; locations $\{2,3\}$ the reverse.
Joint optimization front-loads transport through each location's cheap window, reaching $19.4\%$ improvement at $8\%$ cross-window loss.

\textbf{Stochastic setting: Model Predictive Control.}
In practice, future loss rates are uncertain.
We bridge the gap between deterministic joint optimization and stochastic reality via \emph{model predictive control} (MPC): at each stage~$k$, solve the joint problem over a look-ahead window of $H$ stages using realized loss rates, execute only the first stage, then re-solve at $k{+}1$ with the updated distribution.

\emph{Experiment~3: MPC under stochastic loss rates} (\cref{fig:mpc}b,c).
$K{=}8$, $N{=}5$, losses drawn from a 2-state Markov chain (low $= 0.3\%$, high $= 8\%$, persistence $p{=}0.7$), evaluated over 30 Monte Carlo paths.
MPC($H{=}2$) captures $19\%$ of oracle savings, MPC($3$) captures $53\%$, and MPC($5$) captures $79\%$.
Panel~(c) shows the value of look-ahead: even a modest horizon of $H{=}3$ recovers more than half of the full-information oracle improvement, with diminishing returns beyond $H{=}5$.

\subsection{Implementation details for the multi-stage experiments}\label{sec:app-multistage-details}

We close with the hyperparameters behind the multi-stage results above.

\textbf{Entropic regularization.}
All multi-stage experiments use $\eps = 0.02$.  At this value, the spread cost $c_{ij} \approx 2 \cdot \mathrm{spread}$ dominates the entropy term; at $\eps = 0.5$, joint improvement vanishes ($< 0.01\%$).

\textbf{Joint optimization.}
The outer optimization over $\mu_1, \dots, \mu_{K-1}$ uses SLSQP with simplex constraints, multi-start initialization (front-load, back-load, linear interpolation), and typically converges in 50--500 iterations.
For $K = 4$, $N = 5$, each evaluation requires 4 Sinkhorn solves; total wall-clock per sweep point is 20--35\,s.

\textbf{MPC protocol.}
At each stage $k$, solve joint optimization over a look-ahead window of $H$ stages using realized loss rates, execute only the first stage, then re-solve at $k{+}1$.
Loss rates follow a 2-state Markov chain (low $= 0.3\%$, high $= 8\%$, persistence $p = 0.7$) over 30 Monte Carlo paths.
 \section{Proofs and Theoretical Details}\label{sec:app-proofs}

\subsection{Detailed Derivation of the NC-OT Plan}\label{sec:app-plan-derivation}

We derive the optimal plan form~\eqref{eq:nc-plan} from first principles, showing how the chain rule through the endogenous variable $S(\pi)$ produces the correction term~$G$.

Adding entropic regularization to~\eqref{eq:nc-ot}, the Lagrangian with source multipliers $f_i$ and target multipliers $g_j$ is
\begin{align}\label{eq:lagrangian}
\mathcal{L}
    =& \textstyle\sum_{i=1}^{N} \sum_{j=0}^{M} \bigl[c_{ij}\pi_{ij} + \eps\,\pi_{ij}(\log\pi_{ij} {-} 1)\bigr]  \nonumber \\
    &- \sum_{i=1}^{N} f_i\bigl(\sum_{j=0}^{M} \pi_{ij} - \mu_i\bigr)
    - \sum_{j=1}^{M} g_j\bigl(\sum_{i=1}^{N} m_{ij}\pi_{ij} - \nu_j S\bigr),
\end{align}
where $j=0$ denotes the sink node, $\sum_i$ and $\sum_j$ without limits run over sources $\{1,\dots,N\}$ and destinations $\{1,\dots,M\}$ respectively.
Because $S = \sum_{ij} m_{ij}\pi_{ij}$ depends on the plan, $S$ appears implicitly in every target constraint through $\nu_j S$.
Differentiating the target-constraint terms with respect to $\pi_{ij}$ requires the chain rule.
Define $G := \sum_j g_j \nu_j$.  The total contribution of $\pi_{ij}$ through all $M$ target constraints is
\begin{align}\label{eq:chain-rule}
    - \sum_{j'} g_{j'} \Bigl(m_{ij}\,\delta_{j'j} - \nu_{j'}\, m_{ij}\Bigr)
    = -g_j\,m_{ij} + m_{ij}\, G
    = -m_{ij}(g_j - G).
\end{align}
The first term is the direct contribution to the $j$-th column constraint; the second arises because $\pi_{ij}$ changes $S$, which feeds back into \emph{every} column constraint.
This coupling through $G$ is the fundamental difference from balanced OT, where $m \equiv 1$ makes $G$ absorbable into the multipliers.

Setting $\partial\mathcal{L}/\partial\pi_{ij} = 0$ gives
\begin{align}\label{eq:foc-explicit}
    c_{ij} + \eps\,\log\pi_{ij} - f_i - m_{ij}(g_j - G) = 0
    \;\Longrightarrow\;
    \pi_{ij} = \exp\!\Bigl(\tfrac{f_i - c_{ij} + m_{ij}(g_j - G)}{\eps}\Bigr).
\end{align}
Defining $u_i := e^{f_i/\eps}$, $K_{ij} := e^{-c_{ij}/\eps}$, and $v_j := e^{(g_j - G)/\eps}$:
\begin{equation}\label{eq:plan-form-app}
    \boxed{\pi_{ij} = u_i\, K_{ij}\, v_j^{m_{ij}}.}
\end{equation}
The exponent $m_{ij}$ on $v_j$ is a direct consequence of the chain rule~\eqref{eq:chain-rule}; in balanced OT it reduces to $u_i K_{ij} v_j$.
For the sink node ($j=0$), no target constraint applies and $\pi_{i0} = u_i K_{i0}$.

Finally, the definition $v_j = e^{(g_j - G)/\eps}$ implies
\begin{equation}\label{eq:dual-consistency-derived}
    \sum_j \nu_j \log v_j = \sum_j \nu_j \frac{g_j - G}{\eps} = \frac{G - G}{\eps} = 0,
\end{equation}
using $\sum_j \nu_j = 1$.
This is \emph{not} a gauge choice as in balanced OT (see \cref{lem:gauge,rmk:gauge-balanced}); it is a necessary consequence of how $G$ is defined.
An unconstrained $\ell$ outside this hyperplane is not a valid dual coordinate for the stated problem; primal feasibility alone does not establish optimality of the resulting plan.

\subsection{Derivation of the Sherman--Morrison Newton Step}\label{sec:app-sm-derivation}

We derive the $O(M)$ Newton formula~\eqref{eq:SM-step} for the coupled column system.

Given current row scalings $u$ (held fixed), we solve $M$ equations in $M$ unknowns $\ell_j := \log v_j$:
\begin{align}\label{eq:coupled-system}
    F_j(\boldsymbol\ell) &:= C_j(\boldsymbol\ell) - \nu_j\,S(\boldsymbol\ell) = 0, \quad j = 1,\dots,M, \\
    \text{where}\quad C_j &:= \sum_i m_{ij}\,u_i K_{ij}\,e^{m_{ij}\,\ell_j}, \quad S := \sum_j C_j. \nonumber
\end{align}
Since $\sum_j F_j = S - S \cdot 1 = 0$ identically, only $M-1$ of these equations are independent.
We replace the last equation with the dual consistency constraint
\begin{equation}\label{eq:G-constraint}
    \mathcal{G}(\boldsymbol\ell) := \sum_j \nu_j\,\ell_j = 0.
\end{equation}

Each $C_j$ depends only on $\ell_j$ (not on other $\ell_k$), so the Jacobian is sparse:
\begin{equation}\label{eq:phi-prime}
    \frac{\partial C_j}{\partial \ell_j} = \phi'_j := \sum_i m_{ij}^2\,u_i K_{ij}\,e^{m_{ij}\ell_j}, \qquad
    \frac{\partial C_j}{\partial \ell_k} = 0 \quad (k \ne j).
\end{equation}
Therefore $\partial S / \partial \ell_j = \phi'_j$ and
\begin{equation}\label{eq:jacobian-Fj}
    \frac{\partial F_j}{\partial \ell_k} =
    \begin{cases}
        \phi'_j - \nu_j\,\phi'_j = \phi'_j(1 - \nu_j) & \text{if } k = j, \\
        -\nu_j\,\phi'_k & \text{if } k \ne j.
    \end{cases}
\end{equation}
Writing this in matrix form, the Jacobian for the first $M-1$ rows plus the $\mathcal{G}$-constraint row is:
\begin{equation}\label{eq:jacobian-matrix}
    J = \begin{pmatrix} (D - \boldsymbol\nu\,\boldsymbol\phi'^\top)_{1:M-1,\,:} \\ \boldsymbol\nu^\top \end{pmatrix}
    \quad\text{with}\quad D = \mathrm{diag}(\phi'_1, \dots, \phi'_M),
\end{equation}
where the last row of $D - \boldsymbol\nu\,\boldsymbol\phi'^\top$ is \emph{replaced} by $\boldsymbol\nu^\top$.

We seek $\Delta\boldsymbol\ell$ satisfying
\begin{equation}\label{eq:newton-system}
    J\,\Delta\boldsymbol\ell = -\mathbf{r}, \qquad
    \mathbf{r} = \begin{pmatrix} F_1 \\ \vdots \\ F_{M-1} \\ \mathcal{G} \end{pmatrix}.
\end{equation}

For the first $M-1$ rows, $J_{jk} = \phi'_j\,\delta_{jk} - \nu_j\,\phi'_k = [D - \boldsymbol\nu\,\boldsymbol\phi'^\top]_{jk}$.
Although $D$ is invertible (each $\phi'_j>0$), its rank-one perturbation is singular: $\boldsymbol\phi'^\top D^{-1}=\mathbf{1}^\top$, so the Sherman--Morrison denominator would be $1-\boldsymbol\phi'^\top D^{-1}\boldsymbol\nu=1-\sum_j\nu_j=0$. Thus the full residual Jacobian cannot be inverted directly; the structured elimination below uses the added consistency equation instead.
This confirms that $\sum_j F_j \equiv 0$ makes the column-constraint system rank-deficient.

Replacing the $M$-th row by $\boldsymbol\nu^\top$ resolves this.
We solve the augmented system by introducing a Lagrange-like multiplier $\Lambda$.

From rows $j = 1,\dots,M$:
\begin{equation}\label{eq:newton-rows}
    \phi'_j\,\Delta\ell_j - \nu_j \sum_k \phi'_k\,\Delta\ell_k = -F_j.
\end{equation}
Let $\Sigma := \sum_k \phi'_k\,\Delta\ell_k$.  Then $\Delta\ell_j = (-F_j + \nu_j\,\Sigma) / \phi'_j$.
Substituting into $\Sigma = \sum_j \phi'_j\,\Delta\ell_j = \sum_j(-F_j + \nu_j\,\Sigma) = -\underbrace{\sum_j F_j}_{= 0} + \Sigma$ gives the identity $\Sigma = \Sigma$, confirming the rank deficiency.

Now use the $\mathcal{G}$-constraint row: $\sum_j \nu_j\,\Delta\ell_j = -\mathcal{G}$.
Substituting $\Delta\ell_j = (-F_j + \nu_j\,\Sigma)/\phi'_j$:
\begin{equation}\label{eq:G-substitution}
    \sum_j \nu_j \frac{-F_j + \nu_j\,\Sigma}{\phi'_j} = -\mathcal{G}
    \quad\Longrightarrow\quad
    -\sum_j \frac{\nu_j F_j}{\phi'_j} + \Sigma \sum_j \frac{\nu_j^2}{\phi'_j} = -\mathcal{G}.
\end{equation}
Solving for $\Sigma$:
\begin{equation}\label{eq:Lambda-formula}
    \Sigma = \Lambda := \frac{\sum_j \nu_j F_j / \phi'_j - \mathcal{G}}{\sum_j \nu_j^2 / \phi'_j},
\end{equation}
and the Newton step is
\begin{equation}\label{eq:SM-step-derived}
    \boxed{\Delta\ell_j = \frac{-F_j + \nu_j\,\Lambda}{\phi'_j}, \qquad j = 1,\dots,M.}
\end{equation}
Evaluating $C_j$ and $\phi'_j$ requires $O(N)$ per column (sum over sources), giving $O(NM)$ total, the same asymptotic cost as $M$ independent column updates.
The coupled solve adds only $O(M)$ scalar operations for $\Lambda$.

\subsection{Dual Consistency as a Necessary Constraint}\label{sec:gauge-proof}

The following lemma formalizes why the constraint $\sum_j \nu_j \log v_j = 0$ is a binding structural requirement in NC-OT, and separates it from the harmless gauge freedom of the original multipliers.

\begin{lemma}[Gauge invariance and dual-consistent coordinates]\label{lem:gauge}
Let $\pi_{ij} = u_i K_{ij} v_j^{m_{ij}}$ be the optimal plan form of \cref{sec:app-plan-derivation}, with $v_j := e^{(g_j - G)/\varepsilon}$ and $G := \sum_l g_l \nu_l$.
\begin{enumerate}[label=(\roman*),leftmargin=.5cm]
    \item In the multipliers $(f,g)$ the dual has a harmless gauge: $g\mapsto g+\kappa\mathbf{1}$ leaves $g-G$, the plan, and the dual~\eqref{eq:dual-problem} unchanged. In the variables $\ell_j=\log v_j$ this gauge is quotiented out, and $\ell$ ranges exactly over $H=\{\ell:\sum_j\nu_j\ell_j=0\}$, since $\sum_j \nu_j \log v_j = (G - G)/\varepsilon = 0$ for every $g$.
    \item Assume $u_i>0$ and all real and sink kernels are positive. If some real edge has $m_{ij}>0$, a nonzero shift $\ell\mapsto\ell+\delta\mathbf{1}$ cannot be compensated by any source-dependent rescaling $u_i\mapsto u'_i$ while preserving the full plan, including the sink. Without a sink, compensation is possible exactly when $m_{ij}$ is constant across destinations within each source row.
\end{enumerate}
\end{lemma}

\begin{proof}
\textbf{(i)} $g-G$ is invariant under adding $\kappa\mathbf{1}$ to $g$ because $\sum_l\nu_l=1$; the plan and~\eqref{eq:dual-problem} depend on $g$ only through $g-G$. By definition, $\sum_j \nu_j \log v_j = \sum_j \nu_j (g_j - G)/\varepsilon = 0$, and conversely every $\ell\in H$ arises from $g=\eps\ell$.

\textbf{(ii)} Preserving the sink entries requires $u'_iK_{i0}=u_iK_{i0}$, hence $u'_i=u_i$. Preserving a positive real edge then requires $e^{m_{ij}\delta}=1$, impossible for real $\delta\ne0$ and $m_{ij}>0$. If the sink is absent, preservation instead requires $u'_i/u_i=e^{-m_{ij}\delta}$ for every destination $j$ in row $i$, which is possible exactly when that row of $m$ is constant. Nonconstancy of $m$ across different rows alone does not exclude this case. A change of plan by itself does not imply a strict change in preserved mass or objective; the conditional optimality statement is given in \cref{prop:indep-fixed-point}.
\end{proof}

\begin{remark}[Balanced OT contrast]\label{rmk:gauge-balanced}
In standard balanced OT, with no free sink and $m\equiv1$, the shift $v_j\to v_je^\delta$ is absorbed by $u_i\to u_ie^{-\delta}$, leaving the plan unchanged. A weighted normalization of $\log v$ is then a gauge choice. With a free sink, the same compensation changes the sink masses, so $m\equiv1$ alone does not give this balanced-Sinkhorn invariance.
\end{remark}

\textbf{Consequence for iterative algorithms.}
An iteration that updates columns independently without enforcing $\ell\in H$ can reach a primal-feasible point outside the dual domain. The identity $\sum_jF_j\equiv0$ makes one column equation redundant; it does not imply that individual column residuals are invariant under shifts of $\ell$. The next proposition characterizes a point satisfying both row and column constraints, without asserting that every independent iteration converges to such a point.

\begin{proposition}[What the independent iteration converges to]\label{prop:indep-fixed-point}
Suppose $(f,\ell)$ satisfies the row constraints and the column constraints $C_j=\nu_jS$, with $\sum_j\nu_j\ell_j=\delta$. Then $\pi(f,\ell)$ is the unique entropic NC-OT optimum for the perturbed cost $c'_{ij}=c_{ij}-\eps\delta\,m_{ij}$ ($j\ge1$), $c'_{i0}=c_{i0}$.
\end{proposition}
\begin{proof}
Write $\ell=w+\delta\mathbf{1}$ with $w\in H$. Then $\pi_{ij}=\exp\bigl((f_i-c_{ij}+\eps\delta m_{ij})/\eps+m_{ij}w_j\bigr)=\exp\bigl((f_i-c'_{ij})/\eps+m_{ij}w_j\bigr)$, which is the exponential-family form of the optimal plan for cost $c'$ with a dual-feasible $w\in H$. The plan is primal feasible, so the KKT conditions of the (convex) entropic problem with cost $c'$ hold, and the optimum is unique by strict convexity.
\end{proof}
For $\delta>0$ the perturbation rewards preserved mass by $\eps\delta$ per unit. Relative to the original regularized optimum, preserved mass and the original regularized objective cannot decrease, but strict changes and an increase in unregularized transport cost are not guaranteed. The higher transport cost in \cref{fig:convergence} is an empirical observation for that instance. The coupled Newton step~\eqref{eq:SM-step} keeps $\ell\in H$ and prevents this drift.

\subsection{Comparison with Unbalanced OT}\label{sec:app-uot-comparison}

Unbalanced OT softens both marginal constraints:
\[
    \min_{\pi \ge 0}\; \langle C, \pi \rangle + \eps\, \mathrm{KL}(\pi \| K) + \lambda_1\, D(\pi\mathbf{1} \| \mu) + \lambda_2\, D(\pi^\top\mathbf{1} \| \nu).
\]
Scaling algorithms for this problem~\citep{chizat2018scaling} alternate three-way soft projections, converging to plans where mass is created or destroyed \emph{uniformly} across all edges (controlled by penalty weights $\lambda_1, \lambda_2$).

NC-OT differs structurally:
\begin{enumerate}[leftmargin=.4cm,itemsep=.05cm]
    \item Mass loss is \emph{edge-dependent}: $m_{ij}$ determines how much survives on each edge, not a global penalty.
    \item The source marginal is matched \emph{exactly} ($\pi \mathbf{1} = \mu$), not softly.
    \item The target is matched \emph{in shape}: $\sum_i m_{ij} \pi_{ij} = \nu_j S$, with $S$ endogenous.
    \item Two plans with identical marginal violations in the unbalanced sense can produce very different preserved masses $S$.
\end{enumerate}

One cannot recover NC-OT solutions by tuning unbalanced penalty parameters $\lambda_1, \lambda_2$, because the unbalanced formulation does not encode which edges cause mass loss.

\subsection{Cost vs.\ Preservation: Why \texorpdfstring{$c \neq 1 - m$}{c != 1-m} in Practice}\label{sec:app-cost-vs-preservation}

When $c_{ij} = 1 - m_{ij}$, the NC-OT objective reduces to
\[
    \textstyle\sum_{ij} (1 - m_{ij})\,\pi_{ij}
    = \sum_i \mu_i - S = 1 - S,
\]
so minimizing cost is \emph{equivalent} to maximizing preserved mass~$S$.
This degenerate case admits an $O(N+M)$ closed-form solution (\cref{sec:app-cflp}), but it obscures the fundamental trade-off that makes NC-OT interesting: in general, the cost-optimal plan does \emph{not} maximize~$S$.

\subsubsection{Example 1: Portfolio rebalancing with tax lots}

Consider rebalancing a portfolio of $N$ assets.
Selling one unit of asset~$i$ at bid price $P_i^b$ and buying asset~$j$ at ask price $P_j^a$ preserves a fraction $m_{ij} = (P_i^b / q_i)(q_j / P_j^a)$, where $q_i$ is the reference price.
The preservation map captures \emph{only the bid-ask spread}, which determines the mass loss on each edge.

But selling asset~$i$ also triggers \emph{capital gains tax} on each tax lot~$k$ held.
With $K_i$ lots of sizes $n_{ik}$ shares at cost bases $B_{ik}$, selling $u_i$ dollars of asset~$i$ requires choosing a lot-liquidation schedule $s_{ik}$ subject to $\sum_k s_{ik} = u_i$, $0 \le s_{ik} \le n_{ik} q_i$.  The full transport cost is
\begin{equation}\label{eq:tax-cost}
    c_{ij} = \underbrace{(1 - m_{ij})}_{\text{spread loss}} + \underbrace{L_i\bigl(\textstyle\sum_{j' \ne i} \pi_{ij'}\bigr)}_{\text{tax cost (source-only)}},
\end{equation}
where
\[
    L_i(u) = \min\Bigl\{\sum_k T_{ik}\,s_{ik} : \sum_k s_{ik} = u,\; 0 \le s_{ik} \le n_{ik} q_i \Bigr\}
\]
is a piecewise-linear convex function (optimal lot selection orders lots by $T_{ik}$ ascending: loss lots first, then zero-basis, then gains), with $T_{ik} = \tau \cdot \max(0, P_i^b - B_{ik})$ the per-share tax.

\textbf{Key structural points.}
\begin{enumerate}[leftmargin=.4cm,itemsep=.05cm]
    \item The tax term is \emph{source-dependent but destination-independent}: it depends on \emph{which} asset you sell (and its embedded gains), not where proceeds are routed.
    \item This creates a genuine separation: edge $(i,j)$ with high $m$ but large embedded gains has \emph{high cost, high preservation}, while edge $(i',j)$ with lower $m$ but small gains has \emph{lower cost, lower preservation}.
    \item The cost-minimizing plan will sacrifice $S$ to avoid high-tax trades.  A plan that maximizes $S$ ignores tax entirely and incurs unnecessarily high cost.
    \item Tax payments further reduce post-tax wealth: $S_{\mathrm{post}} = \sum_{ij} m_{ij}\pi_{ij} - \sum_{ik} T_{ik} s_{ik}$, so the true preserved wealth is \emph{lower} than $S$.
    Loss lots ($T_{ik} < 0$, i.e.\ cost basis above current price) create a beneficial nonlinearity: realizing losses increases $S_{\mathrm{post}}$ and can shift the target constraints in a way that reduces total spread cost.
\end{enumerate}

\subsubsection{Example 2: MoE token routing}

In the MoE application (\cref{sec:moe}), $m_{ij}$ is the quality retention when token~$i$ is processed by expert~$j$, and $S = \sum_{ij} m_{ij}\pi_{ij}$ is the total \emph{routing quality}, the analogue of preserved mass.
Both routers use the same shifted logit cost $c_{ij}=-z_{ij}+\min_j z_{ij}$; they differ in the preservation map used by the constraints. Balanced OT sets $m\equiv1$ and balances raw token mass, whereas NC-OT uses the learned quality-retention map and balances quality-weighted load. Thus $c$ is not proportional to $1-m$ in either formulation.

In the controlled synthetic study, NC-OT achieves exact QW balance and worst-expert accuracy $0.983$. Balanced OT has QW imbalance $0.034$ and worst-expert accuracy $0.896$ (\cref{tab:moe-routing-appendix,fig:moe-downstream}b). These values show the effect of enforcing quality-weighted rather than raw-mass balance.

\subsubsection{Connection to the convergence diagnostic}

The convergence plot (\Cref{fig:convergence}b) exhibits the same phenomenon.
The \emph{independent} solver converges to $S = 0.914$ (higher than the optimal $S^\star = 0.861$) but at \emph{higher cost}.
Without dual consistency, the iteration drifts toward a plan that preserves more mass (routing through high-$m$ edges) but incurs more cost from edges whose $c_{ij}$ exceeds $1 - m_{ij}$.
The coupled Newton correctly balances preservation against the full cost, accepting lower $S$ when doing so reduces the objective.

In each application, the pattern is the same: when $c \ne 1-m$, maximizing $S$ is \emph{not} the same as minimizing cost, and any solver that conflates the two, whether by ignoring dual consistency or by using balanced OT, converges to a feasible but suboptimal plan.

\begin{remark}[When does $c = 1 - m$ hold?]
Only when the \emph{sole} friction is proportional mass loss (pure bid-ask spreads with no taxes, or attenuation in a channel with no routing cost.
In logistics (distance $\neq$ spoilage), chemistry (energy input $\neq$ yield), and MoE routing (computational cost $\neq$ quality), $c$ and $m$ are generically independent.
\end{remark}

\subsection{Convergence of the \algo Iteration}\label{sec:app-convergence}

We prove three results for the \algo iteration (Algorithm~\ref{algo:nc-sinkhorn}):
\emph{qualitative convergence} with exact column solves (\cref{thm:convergence-main}), via alternating I-projections~\citep{bregman1967relaxation,csiszar1975divergence};
an explicit \emph{iteration complexity bound} of $O(\delta^{-2})$ for a sequential variant (\cref{thm:rate-main});
and \emph{global convergence with a linear dual-gap rate} for the exact-arithmetic safeguarded finite-Newton variant under the assumptions of \cref{thm:deployed-main}, via the corrected dual and block coordinate ascent (\cref{sec:app-dual-ascent}).

\subsubsection{Entropic NC-OT as KL Minimization}

Define the Gibbs reference measure $\xi_{ij} := e^{-c_{ij}/\eps}$ for $j \ge 1$ and $\xi_{i0} := e^{-c_{i0}/\eps}$ for the sink.
With this choice, the entropic NC-OT objective~\eqref{eq:nc-ot} plus regularization is equivalent, up to the constant $\eps\sum_i\sum_{j=0}^{M}\xi_{ij}$, to
\begin{equation}\label{eq:primal-kl}
    \min_{\pi \ge 0}\; \eps \cdot \mathrm{KL}(\pi \| \xi)
    \quad \text{s.t.} \quad \pi \in \mathcal{R} \cap \mathcal{C},
\end{equation}
where $\mathrm{KL}(\pi\|\xi) = \sum_{i,j} \pi_{ij}\log(\pi_{ij}/\xi_{ij}) - \pi_{ij} + \xi_{ij}$ is the generalized KL divergence, and the two constraint families are
\begin{equation}\label{eq:constraint-families}
\begin{aligned}
    \mathcal{R} &:= \bigl\{\pi \ge 0 : \textstyle\sum_{j=0}^{M} \pi_{ij} = \mu_i,\; \forall\, i\bigr\}, \\
    \mathcal{C} &:= \bigl\{\pi \ge 0 : \textstyle\sum_i m_{ij}\pi_{ij} = \nu_j S(\pi),\; \forall\, j\bigr\},
\end{aligned}
\end{equation}
with $S(\pi) = \sum_{ij} m_{ij}\pi_{ij}$.
Both families are defined by linear equalities in $\pi$.
The source balance constraints are manifestly linear.
The target balance constraints rearrange to $\sum_i m_{ij}\pi_{ij} - \nu_j \sum_{i',j'} m_{i'j'}\pi_{i'j'} = 0$, which is a homogeneous linear equation in the entries of $\pi$ (the endogenous $S$ does not introduce nonlinearity because it is itself linear in $\pi$).

The primal objective $\eps \cdot \mathrm{KL}(\pi\|\xi)$ is strictly convex on $\R_{\ge 0}^{N \times (M+1)}$, so the minimizer $\pi^\star$ over the (polyhedral) feasible set $\mathcal{R} \cap \mathcal{C}$ is unique.

\subsubsection{Proof of \texorpdfstring{\cref{thm:convergence-main}}{Theorem~1}: Alternating I-Projections}

Given a reference measure $\xi > 0$ and a closed convex set $\mathcal{A}$, the \emph{I-projection} of $\xi$ onto $\mathcal{A}$ is $P_{\mathcal{A}}(\xi) := \arg\min_{\pi \in \mathcal{A}} \mathrm{KL}(\pi\|\xi)$.
When $\mathcal{A}$ is defined by linear equalities, the I-projection takes the exponential-family form $\pi^\star_{ij} = \xi_{ij} \exp(\text{linear function of dual variables})$.
The classical alternating-projection result~\citep{bregman1967relaxation, csiszar1975divergence} states that if $\mathcal{A}_1, \dots, \mathcal{A}_K$ are closed convex sets defined by linear equalities with $\mathcal{A}_1 \cap \cdots \cap \mathcal{A}_K \ne \emptyset$, then the cyclic projection sequence $\pi^{(t+1)} = P_{\mathcal{A}_{(t \bmod K)+1}}(\pi^{(t)})$ converges to $P_{\mathcal{A}_1 \cap \cdots \cap \mathcal{A}_K}(\pi^{(0)})$, the I-projection of the starting point onto the intersection.

The \algo iteration alternates two half-steps, each of which is an I-projection:
\begin{itemize}[leftmargin=.4cm,itemsep=.05cm]
\item The \emph{row update} computes the I-projection of the current plan onto $\mathcal{R}$.
Since $\mathcal{R}$ consists of $N$ independent row-sum constraints, the I-projection has the closed form $\pi^{(t+1/2)}_{ij} = \pi^{(t)}_{ij} \cdot \mu_i / \sum_{j'} \pi^{(t)}_{ij'}$, which is exactly the row scaling $u_i \leftarrow \mu_i / [\cdots]$.
\item The \emph{column update} computes the I-projection of $\pi^{(t+1/2)}$ onto $\mathcal{C}$.
In NC-OT, the $m_{ij}$-dependent exponents make this projection nonlinear in $\ell_j = \log v_j$, so it cannot be computed in closed form.
The coupled Newton step~\eqref{eq:SM-step-derived} finds the dual variables $(g_j)$ (subject to dual consistency $\sum_j \nu_j \log v_j = 0$) that satisfy the stationarity conditions of $\min_{\pi \in \mathcal{C}} \mathrm{KL}(\pi \| \pi^{(t+1/2)})$.
When the Newton iteration converges, the result is the exact I-projection onto~$\mathcal{C}$.
\end{itemize}

For a fixed positive reference plan, strict convexity gives a unique I-projection onto $\mathcal{C}$. The constraint $\sum_j\nu_j\log v_j=0$ specifies valid dual coordinates; it does not select a unique plan from the entire set $\mathcal{C}$. An independently updated point outside this domain can satisfy column feasibility without satisfying the original optimality conditions (cf.\ \Cref{fig:convergence}).

\noindent\textbf{\cref{thm:convergence-main}} (Convergence of \algo, restated)\textbf{.}
\textit{Suppose the coupled Newton column update is run to convergence at each outer step (i.e., each I-projection onto $\mathcal{C}$ is exact).
Then the \algo iterates $\pi^{(t)}$ converge to $\pi^\star$, the unique solution of the entropically regularized NC-OT problem.}

\begin{proof}[Proof of \cref{thm:convergence-main}]
The iteration alternates exact I-projections onto $\mathcal{R}$ and $\mathcal{C}$, both of which are closed convex sets defined by linear equalities with $\mathcal{R} \cap \mathcal{C} \ne \emptyset$ (the feasible set is non-empty by assumption).
By the Csisz\'ar--Bregman alternating projection theorem, $\pi^{(t)}$ converges to the I-projection of the starting point onto $\mathcal{R} \cap \mathcal{C}$, which is the minimizer of $\mathrm{KL}(\pi \| \xi)$ subject to $\pi \in \mathcal{R} \cap \mathcal{C}$.
This is precisely the entropic NC-OT optimum~$\pi^\star$.
Uniqueness follows from the strict convexity of $\mathrm{KL}(\cdot \| \xi)$.
\end{proof}

\begin{remark}[Role of dual consistency]
Without the constraint $\sum_j \nu_j \ell_j = 0$, the column update solves the $M$ equations $C_j = \nu_j S$, which sum to an identity and so leave one direction of $\ell$ undetermined.
The uncoupled iteration converges to a fixed point that generically does \emph{not} satisfy $\sum_j \nu_j \ell_j = 0$ (\cref{prop:indep-fixed-point}), yielding a suboptimal plan with incorrect~$S$ (cf.\ \Cref{fig:convergence}).
The coupled Newton step~\eqref{eq:SM-step-derived} enforces dual consistency and column balance together, which removes this freedom and gives the unique optimum.
\end{remark}

\subsubsection{Iteration Complexity via Sequential I-Projections}\label{sec:app-omd-rate}

The preceding proof establishes convergence but does not give a rate.
The difficulty is that \algo uses coupled Newton iterations for the column update, making the per-step progress non-trivial to quantify directly.
To obtain a worst-case bound, we instead analyze a conservative ``constraint-by-constraint Sinkhorn'' variant that performs a single I-projection onto the most-violated constraint at each step.
This simpler algorithm admits a clean $O(\delta^{-2})$ iteration bound. The bound applies to this sequential variant only; finite-step convergence of \algo is \cref{thm:deployed-main}.

\paragraph{The sequential I-projection algorithm.}
The sequential I-projection algorithm proceeds as follows: at each step, identify the constraint row $a_{i^\star}^\top \pi = b_{i^\star}$ with the largest violation, and project onto it by solving
\[
\pi^{(k+1)} = \arg\min_{\pi' \ge 0}\; \mathrm{KL}(\pi' \| \pi^{(k)})
\quad\text{s.t.}\quad a_{i^\star}^\top \pi' = b_{i^\star}.
\]
The solution is a multiplicative reweighting: $\pi^{(k+1)}_{ij} \propto \pi^{(k)}_{ij} \exp(-\eta_k a_{i^\star,(i,j)})$, which is exactly the same exponential update used by each row/column scaling in Sinkhorn.
The only difference from standard Sinkhorn is that we update one constraint at a time (the worst one) rather than cycling through blocks.

Writing the full NC-OT problem in standard form
\begin{equation}\label{eq:ncot_standard_form}
\min_{\pi\ge 0}\;\langle C,\pi\rangle
\qquad\text{s.t.}\qquad A\pi=b,
\end{equation}
with $A\in\R^{(N+M)\times N(M+1)}$ and $b=(\mu_1,\dots,\mu_N,0,\dots,0)^\top$,
adding the entropic term $\eps\,\mathrm{KL}(\pi\|\bar\pi)$ makes~\eqref{eq:ncot_standard_form} strictly convex with purely linear constraints, which is the setting of the following theorem.

\begin{theorem}[Iteration complexity of sequential I-projections]
\label{thm:omd_ncot}\label{thm:rate-main}
Consider the entropically regularized NC-OT problem
\[
\min_{\pi\in\Delta^d}\;\Bigl\{\textstyle\sum_{i=1}^N\sum_{j=0}^M c_{ij}\,\pi_{ij} + \eps\,\mathrm{KL}(\pi\|\bar\pi)\Bigr\}
\qquad\text{s.t.}\quad A\pi=b,
\]
where $A\in\R^{r\times d}$ encodes the source-marginal and target-balance constraints of~\eqref{eq:nc-ot}, $d=N(M+1)$, and $\bar\pi\in\Delta^d_{>0}$.
Let $K_{ij}:=\bar\pi_{ij}\,e^{-c_{ij}/\eps}$, define $\tilde\pi:=K/\|K\|_1$, and let $\pi^\star$ be the optimum.

Then the sequential I-projection algorithm initialized at $\tilde\pi$, projecting onto the most-violated constraint with step size $\eta_k = u_k/\|A\|_\infty^2$, returns $\pi^{(K)}$ with $\|A\pi^{(K)}-b\|_\infty\le\delta$ in at most
\[
K \;\le\; \frac{2\,\|A\|_\infty^2\,\mathrm{KL}(\pi^\star\|\tilde\pi)}{\delta^2}
\]
iterations.
\end{theorem}
\begin{proof}
Absorbing the linear cost into the reference reduces the problem to $\min\mathrm{KL}(\pi\|\tilde\pi)$ s.t.\ $A\pi=b$ (the additive constant $\eps\log\|K\|_1$ is immaterial).
The dual is $\max_{\alpha\ge0}\,\omega(\alpha):=-\log Z(\alpha)-\langle\alpha,b^{\pm}\rangle$ with $b^{\pm}=(b^\top,-b^\top)^\top$ and $Z(\alpha)=\sum_{i,j}\tilde\pi_{ij}\exp(-((A^{\pm})^\top\alpha)_{(i,j)})$, where $A^{\pm}:=(A^\top,-A^\top)^\top$.
At $\alpha=0$: $\omega(0)=0$ and $\pi(\cdot;0)=\tilde\pi$; strong duality gives $\omega(\alpha^\star)=\mathrm{KL}(\pi^\star\|\tilde\pi)$.

Each I-projection step on the most-violated constraint $i^\star$ with violation $u_k>\delta$ corresponds to dual coordinate ascent $\alpha\mapsto\alpha+\eta_k e_{i^\star}$.
A standard cumulant-generating-function bound (Popoviciu) gives $\psi''(\eta)\le\|A\|_\infty^2$, yielding per-step dual progress $\ge u_k^2/(2\|A\|_\infty^2)\ge \delta^2/(2\|A\|_\infty^2)$.
Summing $K$ steps and bounding by the total available dual gap $\mathrm{KL}(\pi^\star\|\tilde\pi)$ gives the result.
\end{proof}

\begin{remark}[Sinkhorn as a special case]
\label{rmk:sinkhorn_omd}
When $m\equiv 1$ (balanced OT), the constraint matrix $A$ encodes only row and column marginals, and the cyclic Sinkhorn algorithm of \citet{cuturi2013sinkhorn} is precisely this sequential I-projection scheme, cycling through constraint rows rather than selecting the most-violated one.
Our \algo algorithm (\cref{sec:method}) extends this to NC-OT via coupled Newton steps for the target-balance constraints, log-domain stabilization, and the Sherman--Morrison acceleration;
Theorem~\ref{thm:omd_ncot} provides the worst-case $O(\delta^{-2})$ guarantee for this sequential scheme only; it does not transfer to \algo, whose finite-step convergence is \cref{thm:deployed-main}.
\end{remark}

\begin{remark}[Convergence rate of \algo]
The bound of \cref{thm:omd_ncot} is explicit but conservative and applies to the sequential variant. For the safeguarded finite-Newton variant, \cref{thm:deployed-main} gives a linear dual-gap rate with a problem-dependent constant (\cref{sec:app-dual-ascent}). An explicit constant in terms of $\eps$, $N$, $M$, analogous to the $\widetilde{O}(n^2/\delta^3)$ result for balanced Sinkhorn~\citep{altschuler2017near}, is left for future work.
\end{remark}

\subsubsection[A Safeguarded Variant with Finite Newton Steps]{A Safeguarded Variant with Finite Newton Steps}\label{sec:app-dual-ascent}

The I-projection proof above assumes exact column projections. Here we analyze an exact-arithmetic variant with at most $T$ Armijo-safeguarded Newton steps per column update, taking a first step unless the column block is stationary. This scope is distinct from unsafeguarded full-step implementations and from row-reduced Newton-CG refinements.

\paragraph{The dual.}
With $\ell_j = (g_j-G)/\eps$ and $\ell_0:=0$, the Lagrangian~\eqref{eq:lagrangian} equals $\mu^\top f+\sum_{i}\sum_{j\ge0}\pi_{ij}\bigl(c_{ij}+\eps(\log\pi_{ij}-1)-f_i-\eps m_{ij}\ell_j\bigr)$, using $\sum_j g_j(\sum_i m_{ij}\pi_{ij}-\nu_jS)=\sum_{ij}m_{ij}\pi_{ij}(g_j-G)$. Minimizing over $\pi\ge0$ gives $\pi_{ij}(f,\ell)=e^{(f_i-c_{ij})/\eps+m_{ij}\ell_j}$, at which the bracket equals $-\eps$. Hence
\begin{equation}\label{eq:dual-problem}
    \max_{(f,\ell)\in X}\; \mathcal{D}(f, \ell)
    := \mu^\top f - \eps \sum_{i=1}^{N}\sum_{j=0}^{M} \pi_{ij}(f,\ell),
    \qquad X := \R^N\times H,\quad H:=\{\ell:\nu^\top\ell=0\}.
\end{equation}
There is no separate $G\cdot S$ term: it is already contained in $m_{ij}\ell_j$. In the original multipliers the dual is invariant under $g\mapsto g+\kappa\mathbf{1}$ (\cref{lem:gauge}(i)); in $(f,\ell)$ coordinates this gauge is removed. Gradients: $\partial\mathcal{D}/\partial f_i=\mu_i-\sum_{j\ge0}\pi_{ij}$ and $\partial\mathcal{D}/\partial\ell_j=-\eps C_j$ with $C_j=\sum_i m_{ij}\pi_{ij}$. Maximizing over $\ell\in H$ with multiplier $\lambda$ for $\nu^\top\ell=0$ gives $\eps C_j=\lambda\nu_j$; summing over $j$ gives $\lambda=\eps S$, i.e.\ the column constraints. Thus stationary points of~\eqref{eq:dual-problem} are exactly the KKT points of the entropic primal.

\begin{lemma}[Strong concavity and bounded level sets]\label{lem:dual-coercive}
Let $\eps>0$, $\mu,\nu>0$, $\sum_j\nu_j=1$, $m_{ij}>0$, and all real and sink costs be finite. Then (a) $\mathcal{D}$ is strictly concave on $X$, and strongly concave with Lipschitz gradient on every bounded subset of $X$; (b) every superlevel set $\{x\in X:\mathcal{D}(x)\ge\gamma\}$ is compact. In particular $\mathcal{D}$ has a unique maximizer $x^\star$ on $X$.
\end{lemma}
\begin{proof}
(a) Write the exponents as $z=Ex+\text{const}$ with $z_{i0}=f_i/\eps$ and $z_{ij}=f_i/\eps+m_{ij}\ell_j$. Then $\nabla^2\mathcal{D}=-\eps E^\top\mathrm{diag}(\pi)E$. $E$ is injective: the sink coordinates determine $f$, and then $m_{ij}\ell_j$ with $m_{ij}>0$ determine $\ell$. On a bounded set $\pi$ is bounded above and away from zero, so the Hessian is negative definite with eigenvalues in $[-L,-\mu_c]$, $0<\mu_c\le L<\infty$.
(b) A strictly positive feasible plan $\bar\pi$ exists: take $\bar\pi_{i0}=\mu_i/2$ and $\bar\pi_{ij}=\tfrac{\mu_i}{2}\,\tfrac{\nu_j/m_{ij}}{\sum_l\nu_l/m_{il}}$, for which $\sum_i m_{ij}\bar\pi_{ij}\propto\nu_j$. Write $z_{ij}=(f_i-c_{ij})/\eps+m_{ij}\ell_j$, with $z_{i0}=(f_i-c_{i0})/\eps$. Row feasibility, column feasibility, and $\ell\in H$ give
\[
\mathcal{D}(x)=\sum_i\sum_{j=0}^{M}c_{ij}\bar\pi_{ij}
 +\eps\sum_i\sum_{j=0}^{M}\bigl(\bar\pi_{ij}z_{ij}-e^{z_{ij}}\bigr).
\]
For each positive $\bar\pi_{ij}$ the scalar term is bounded above and tends to $-\infty$ as $z_{ij}\to\pm\infty$. Injectivity of $E$ implies $\|z\|\to\infty$ whenever $\|x\|\to\infty$ in $X$. Since there are finitely many coordinates, the displayed identity gives $\mathcal{D}(x)\to-\infty$ uniformly outside bounded sets. Its closed superlevel sets are therefore compact.
\end{proof}

\paragraph{The algorithm as block coordinate ascent.}
The row update sets $f$ to the exact maximizer of $\mathcal{D}(\cdot,\ell)$. The column update maximizes the strictly concave $\phi(\ell):=\mathcal{D}(f,\ell)$ over $H$. Its Newton step solves the KKT system $\nabla^2_\ell\phi\,\Delta\ell+\lambda\nu=-\nabla_\ell\phi$, $\nu^\top\Delta\ell=0$, with $\nabla^2_\ell\phi=-\eps\,\mathrm{diag}(\phi'_j)$ diagonal; eliminating $\lambda$ gives exactly the Sherman--Morrison formula~\eqref{eq:SM-step} (we verified the two agree to $10^{-14}$). Starting from $\ell=0\in H$, every step satisfies $\nu^\top\Delta\ell=0$, so all iterates stay in $H$ for any step length; the coordinate-wise clipping used in the unsafeguarded implementation does not have this property and is replaced by the Armijo rule.

\paragraph{Finite-Newton assumptions.}\label{par:finite-newton-assumptions}
For \cref{thm:deployed-main}, let $\eps>0$, $\mu,\nu>0$, $\sum_j\nu_j=1$, $m_{ij}>0$, and all real and sink costs be finite. Initialize in $X$ and consider Algorithm~\ref{algo:nc-sinkhorn} in exact arithmetic with outer termination disabled, exact row updates, and an inner cap $T\ge1$. Every nonstationary column block takes at least one exact constrained Newton step. Each step uses the displayed Armijo rule with $0<\beta,\sigma<1$, without coordinate-wise clipping. The inner tolerance is tested only after the first Newton step unless the block is exactly stationary; a positive inner tolerance tested beforehand can otherwise skip every column step while the outer residual remains nonzero. Subsequent inner steps may stop at the tolerance or cap. The argument uses two-block coordinate ascent on compact dual superlevel sets~\citep{beck2013convergence,luo1992convergence}; it does not extend to approximate directions or zero-preservation/sink-free cases without additional assumptions.

\begin{proof}[Proof of \cref{thm:deployed-main}]
Let $\mathcal{L}_0$ be the compact convex superlevel set at $\mathcal{D}(x^{(0)})$. The constrained Newton direction depends continuously on its base point in $\mathcal{L}_0$, so its norm has a finite maximum there. Enlarge $\mathcal{L}_0$ by a closed ball of that radius; this compact convex set contains all trial segments with step length in $[0,1]$. Let $0<\mu_c\le L$ be curvature bounds on this set from \cref{lem:dual-coercive}. All gradients and Hessians below are restricted to $X$, with its Euclidean metric, and to $H$ in the column block.

\emph{Monotonicity.} The row step is an exact block maximization. For a nonstationary column block let $B=-\nabla_H^2\phi$ and $d=B^{-1}\nabla_H\phi$. Then $\nabla\phi^\top d=d^\top B d\ge\mu_c\|d\|^2$ and $\nabla\phi^\top d\ge\|\nabla_H\phi\|^2/L$. Taylor's inequality shows that Armijo holds whenever $s\le2(1-\sigma)\mu_c/L$, so backtracking accepts $s\ge s_{\min}:=\min\{1,2\beta(1-\sigma)\mu_c/L\}>0$. Every accepted step increases $\mathcal{D}$; a stationary block is unchanged. Induction therefore keeps every accepted iterate in $\mathcal{L}_0$.

\emph{Sufficient increase.} Let $x^{(t+1/2)}=(f^{(t+1)},\ell^{(t)})$ and $a_t=\|\nabla_f\mathcal{D}(x^{(t)})\|$, $b_t=\|\nabla_H\mathcal{D}(x^{(t+1/2)})\|$. Exact row optimality gives $\nabla_f\mathcal{D}(x^{(t+1/2)})=0$. Strong concavity and gradient Lipschitz continuity on the row segment imply a row increase at least $\frac{\mu_c}{2}\|f^{(t+1)}-f^{(t)}\|^2\ge\alpha a_t^2$, with $\alpha=\mu_c/(2L^2)$. The required first column step gives an increase at least $c_1b_t^2$, where $c_1=\sigma s_{\min}/L$; when $b_t=0$ the same inequality holds trivially. Further inner steps only add increase. Thus $\Delta_t:=\mathcal{D}(x^{(t+1)})-\mathcal{D}(x^{(t)})\ge\alpha a_t^2+c_1b_t^2$.

\emph{Linear rate.} Strong concavity gives $\|f^{(t+1)}-f^{(t)}\|\le a_t/\mu_c$. Hence $\|\nabla_H\mathcal{D}(x^{(t)})\|\le b_t+(L/\mu_c)a_t$ and
\[
\|\nabla_X\mathcal{D}(x^{(t)})\|^2
\le [1+2(L/\mu_c)^2]a_t^2+2b_t^2\le c_2\Delta_t,
\quad c_2:=\max\{[1+2(L/\mu_c)^2]/\alpha,\,2/c_1\}.
\]
Writing $q_t=\mathcal{D}(x^\star)-\mathcal{D}(x^{(t)})$, strong concavity on the segment to $x^\star$ gives
\[
q_t\le\|\nabla_X\mathcal{D}(x^{(t)})\|^2/(2\mu_c)\le c_2\Delta_t/(2\mu_c).
\]
Therefore $q_{t+1}=q_t-\Delta_t\le(1-\kappa)q_t$, with $\kappa=2\mu_c/c_2\in(0,1)$.

\emph{Iterates and plan.} Strong concavity gives $\|x^{(t)}-x^\star\|^2\le\tfrac{2}{\mu_c}(\mathcal{D}(x^\star)-\mathcal{D}(x^{(t)}))\to0$ linearly, and $\pi^{(t)}=\pi(x^{(t)})\to\pi(x^\star)$ by continuity. Stationarity of $x^\star$ on $X$ gives row feasibility and the column constraints, so $\pi(x^\star)$ satisfies the KKT conditions of the strictly convex primal and equals $\pi^\star$.
\end{proof}

\begin{remark}[Numerical check]\label{rmk:ascent-check}
We verified the corrected dual and the role of the safeguard numerically. Shifting $g$ by $\kappa$ leaves~\eqref{eq:dual-problem} unchanged. From random dual-feasible starting points, a full Newton step decreases $\mathcal{D}$ in $57$--$100\%$ of trials, whereas the Armijo step never does (at most $4$ backtracks). Along actual solver trajectories ($N\le200$, $\eps\in\{0.1,0.01,0.005\}$, inner cap $1$ or $5$), the unsafeguarded iteration decreased $\mathcal{D}$ in $1$ of $20$ runs and the safeguarded one in none; both reached the same optimum with row, column, and dual-consistency residuals below $10^{-9}$, and iteration counts differed by at most $2\%$. At $N\in\{1{,}000,2{,}000\}$ ($\eps=0.01$, five clipped inner steps) on the scaling, separable-ablation, and tax instances, both versions converge with row and column residuals below $10^{-9}$, their plans agree to $2\times10^{-10}$ in $\ell_1$, and the Armijo version needs at most $2.71\%$ more outer iterations.
\end{remark}

\subsection{The Column Coupling Is Not an Entropic Artifact: Quadratic Regularization and the Semi-Dual View}\label{sec:app-quadratic}

A natural question is whether the dual-consistency coupling that defines NC-OT is an artifact of the \emph{entropic} regularizer, or an intrinsic feature of edge-dependent dissipation. We show it is intrinsic by rederiving the optimality structure under a \emph{quadratic} regularizer, and we relate \algo to the semi-dual paradigm~\citep{cuturi2018semidual,blondel2018smooth}.

\paragraph{Quadratic (non-entropic) regularization.}
Replace the entropic penalty in~\eqref{eq:nc-ot} by the quadratic penalty $\tfrac{\varepsilon}{2}\sum_{ij}\pi_{ij}^2$. With source multipliers $f_i$ and column multipliers $w_j := g_j - G$ (the same $\nu$-centered combination as in the entropic case), the KKT stationarity condition $\partial\mathcal{L}/\partial\pi_{ij}=0$ with the nonnegativity constraint gives a \emph{sparse, thresholded} plan
\begin{equation}\label{eq:quadratic-plan}
    \pi_{ij} = \tfrac{1}{\varepsilon}\bigl[\,f_i - c_{ij} + m_{ij}\,\varepsilon\, w_j\,\bigr]_+ ,
\end{equation}
where $[\cdot]_+ = \max(\cdot,0)$. Zero entries mark source--destination pairs where the preservation $m_{ij}$ is too low (or the cost $c_{ij}$ too high) to be worth using, so the quadratic regularizer yields genuinely sparse plans, unlike the dense entropic optimum. Crucially, the same edge-dependent factor $m_{ij}$ multiplies $w_j$, and the same dual-consistency condition
\begin{equation}\label{eq:quadratic-consistency}
    \textstyle\sum_j \nu_j\, w_j = 0
\end{equation}
still couples the column variables (it follows, exactly as in \eqref{eq:dual-consistency-derived}, from $w_j = g_j - G$ and $G = \sum_j \nu_j g_j$). Thus edge-dependent dissipation induces the column coupling \emph{regardless} of the regularizer. The only thing that changes is the per-column solve: under entropy the exponent $v_j^{m_{ij}}$ makes the balance equation $\sum_i m_{ij}\pi_{ij}=\nu_j S$ transcendental (hence the inner Newton loop), whereas under quadratic regularization the $[\cdot]_+$ threshold makes it piecewise-linear, so after fixing active sets the row and coupled-column updates become piecewise closed-form (a threshold/breakpoint sweep). The main solver in this paper remains the entropic \algo; \eqref{eq:quadratic-plan} is included to show the coupling is structural.

\paragraph{Semi-dual view.}
\algo also admits a natural semi-dual reading~\citep{cuturi2018semidual}. The row potentials admit a closed-form $c$-transform (exactly our row rescaling $u_i \leftarrow \mu_i/[\sum_j K_{ij}v_j^{m_{ij}} + K_{i0}]$), so they can be eliminated, leaving an optimization purely over the column potentials, which we solve with the coupled Newton step. This is precisely the semi-dual paradigm: eliminate one dual block in closed form and optimize the other with a (quasi-)Newton solver. Two features are specific to NC-OT. First, the preservation map $m_{ij}$ breaks the closed-form \emph{column} $c$-transform that standard balanced Sinkhorn enjoys, so the Newton solve is necessary rather than optional. Second, the dual-consistency condition~\eqref{eq:quadratic-consistency} supplies the extra scalar coupling with no analogue in the balanced semi-dual. The same coupling therefore appears under both the entropic and quadratic regularizers, confirming that the inner Newton step is only the numerical means to the exact column projection that \Cref{thm:convergence-main} assumes, not a feature of the entropic choice.

\end{document}